\documentclass{article} 
\usepackage{iclr2027_conference,times}

\usepackage{amsmath,amsfonts,bm}

\def\eqref#1{equation~\ref{#1}}

\def\1{\bm{1}}

\def\eps{{\epsilon}}

\DeclareMathAlphabet{\mathsfit}{\encodingdefault}{\sfdefault}{m}{sl}
\SetMathAlphabet{\mathsfit}{bold}{\encodingdefault}{\sfdefault}{bx}{n}

\newcommand{\E}{\mathbb{E}}

\newcommand{\R}{\mathbb{R}}

\usepackage{hyperref}
\hypersetup{hidelinks}
\usepackage{url}
\usepackage{adjustbox}
\usepackage{booktabs}
\usepackage{multirow}
\usepackage{amsmath}
\usepackage{amssymb}
\usepackage{amsthm} 
\usepackage{cleveref}
\usepackage{algorithm}
\usepackage{mathtools}
\usepackage{graphicx}
\usepackage{enumitem}
\graphicspath{{figures/}{iclr2027/figures/}}
\definecolor{oursblue}{RGB}{0,102,255}
\newcommand{\oursresult}[1]{%
  {\color{oursblue}\textit{Ours: }\(#1\)}%
}

\newif\ifmarkrevisions
\markrevisionstrue
\ifmarkrevisions
  \definecolor{revcolor}{RGB}{0,0,255}
\else
  \definecolor{revcolor}{RGB}{0,0,0}
\fi

\newcommand{\Pp}{\mathbb{P}}
\newcommand{\cA}{\mathcal{A}}
\newcommand{\cV}{\mathcal{V}}
\newcommand{\cH}{\mathcal{H}}

\newcommand{\polylog}{\operatorname{polylog}}
\newcommand{\Reg}{\mathsf{Reg}}

\newcommand{\wtO}{\widetilde O}

\newtheorem{theorem}{Theorem}[section]
\newtheorem{lemma}[theorem]{Lemma}
\newtheorem{proposition}[theorem]{Proposition}

\newtheorem{remark}[theorem]{Remark}

\newenvironment{restatedtheorem}[2]{%
  \renewcommand{\thetheorem}{\ref*{#1}}%
  \addtocounter{theorem}{-1}%
  \begin{theorem}[#2]%
}{%
  \end{theorem}%
}

\providecommand{\ket}[1]{\lvert #1\rangle}

\title{Quantum Heavy-Tailed Bandits: Improved \\ Dimension Dependence and Lower Bounds}

\author{Yulian Wu \\
 Department of Mathematics \\
National University of Singapore\\
 \texttt{yulian.wu@nus.edu.sg} 
 \And
\textbf{Vincent Y. F. Tan} \\
Department of Mathematics \\
    Department of Electrical and Computer Engineering \\
National University of Singapore  \\
\texttt{vtan@nus.edu.sg}
\And
Xuchuang Wang\thanks{Corresponding author.} \\
Department of Computer Science \\
Hong Kong Baptist University \\
\texttt{xuchuangw@hkbu.edu.hk}
}

\iclrfinalcopy 
\begin{document}

\maketitle


\begin{abstract}
  We study stochastic multi-armed and linear bandits with heavy-tailed rewards under quantum access. The learner chooses one action at a time and accesses a quantum procedure representing that action’s reward distribution, which it can run forwards and backwards to estimate the expected reward. Assume that the reward $Y_a$ associated with each action $a$ satisfies $\mathbb{E}|Y_a|^{1+\alpha}\le 1$, where $\alpha\in(0,1]$. For $K$ arms and a budget of $T$ oracle queries, with $T$ at least a constant multiple of $K$, we achieve regret $\widetilde O\!\left(K^{2\alpha/(1+\alpha)}T^{(1-\alpha)/(1+\alpha)}\right)$ and prove a lower bound matching up to logarithmic factors. This improves the linear dependence on $K$ in Wu et al.\ (2023) whenever $\alpha<1$. For $d$-dimensional linear bandits with $T\ge d$, we obtain the same exponent in $T$, with dimension dependence $d^{1/2+\alpha/(1+\alpha)}$ for finite action sets and $d^{1/2+2\alpha/(1+\alpha)}$ for general compact action sets. The finite-action bound depends only logarithmically on the number of actions; the compact-action result assumes access to routines for experimental design and linear optimization. These results improve the quadratic dimension dependence of Wu et al.\ (2023) over their established range
  $\alpha\in[1/3,1]$ and extend regret guarantees to the full range $\alpha\in(0,1]$. The improvements come from jointly allocating estimation queries across actions and reconstructing linear rewards from a small set of representative actions. We also establish worst-case lower bounds for linear bandits and extend the analysis to bounded central moments. Numerical simulations illustrate the theoretical trade-offs.
\end{abstract}

\section{Introduction}
\label{sec:introduction}

Stochastic bandits provide a basic framework for learning to make decisions from uncertain rewards. In many applications, however, rare observations can be much larger than typical rewards, making bounded or sub-Gaussian assumptions restrictive. Classical heavy-tailed bandit algorithms address this difficulty through robust estimation under bounded low-order moments \citep{bubeck2013}. For linear bandits, the learner must additionally exploit shared structure across actions, and recent work shows that the dimension and the size of the action set play distinct roles in determining regret \citep{tajdini2025}. Understanding these dependencies is essential for identifying the statistical cost of learning from heavy-tailed
rewards. 

Quantum access offers a different way to estimate expected rewards. In the quantum reward-oracle model, the learner selects an action classically and accesses its reward distribution through a quantum procedure that can be applied forwards and backwards. Each oracle invocation counts as one bandit round and incurs the regret associated with that action. Quantum mean estimation can therefore reduce the number of costly interactions needed to distinguish competing actions. This approach yields logarithmic regret upper bounds for bounded-reward bandits \citep{wan2023}. Under a bounded raw moment of order $1+\alpha$, \citet{wu2023quantum} established quantum heavy-tailed regret upper bounds for multi-armed bandits and, when $\alpha\in[1/3,1]$, linear bandits. Their bounds improve the horizon dependence over classical guarantees but retain linear dependence on the number of arms and quadratic dependence on the linear dimension.

These results leave two questions unresolved: whether the arm dependence is minimax optimal, and how effectively quantum estimation can exploit linear structure. Answering them requires more than a scalar estimation guarantee. For upper bounds, estimation costs must be allocated across actions under a shared query budget, with each query charged according to its action's suboptimality. In linear bandits, estimates obtained from a small collection of actions must also provide reliable predictions over the entire active set. For lower bounds, classical sample-based testing arguments must be replaced by arguments that accommodate coherent queries, intermediate measurements, and data-dependent stopping.

We address these questions through regret lower bounds and improved analyses of design-based phased elimination. Throughout the main paper, rewards satisfy the bounded raw-moment condition $\mathbb{E}|Y_a|^{1+\alpha}\le u$ for $\alpha\in(0,1]$. For clarity, the following overview normalizes $u=1$ and reports the leading regret terms; our theorems retain the moment-scale dependence and additive logarithmic terms.
\begin{itemize}[leftmargin=*]
  \item \textbf{Minimax guarantees for quantum heavy-tailed multi-armed bandits.}
        For $K$ actions, we obtain regret
        $\widetilde O\left(K^{2\alpha/(1+\alpha)}T^{(1-\alpha)/(1+\alpha)}\right)$
        and a matching lower bound up to logarithmic factors.
        This characterizes the optimal arm and horizon dependence and
        improves the previous linear dependence on $K$ whenever $\alpha<1$.
        The upper-bound improvement follows from retaining the shared
        budget constraint across active actions in the regret analysis.
  \item \textbf{Improved dimension dependence for quantum heavy-tailed linear bandits.}
        For a finite action set of size $n$, we establish the leading bound
        $\widetilde O\left(d^{1/2+\alpha/(1+\alpha)}
            (\log(nT))^{2\alpha/(1+\alpha)}
          T^{(1-\alpha)/(1+\alpha)}\right)$.
        For general compact action sets, we obtain
        $\widetilde O\left(d^{1/2+2\alpha/(1+\alpha)}
          T^{(1-\alpha)/(1+\alpha)}\right)$,
        independently of cardinality and covering numbers, assuming
        access to experimental-design and linear-optimization oracles.
        These results improve the prior quadratic dimension dependence
        over its established parameter range $\alpha \in [1/3,1]$ and extend guarantees to
        every $\alpha\in(0,1]$.
        The algorithms estimate a small design support and reconstruct
        active-action means, using distinct aggregation arguments for
        finite and general action sets.
  \item \textbf{Lower bounds under adaptive quantum access.}
        We combine novel rare-event reward constructions with a stopped-query
        hybrid argument that lower-bounds the expected number of queries
        needed for reliable testing.
        A bandit-to-testing reduction yields the matching multi-armed
        lower bound and the linear-bandit lower bound
        $\Omega\left(d^{2\alpha/(1+\alpha)}
          T^{(1-\alpha)/(1+\alpha)}\right)$.
        The linear constructions cover both finite action sets and
        compact infinite action sets.
\end{itemize}

For multi-armed bandits, the $K^{2\alpha/(1+\alpha)}$ rate comes from the analysis and not from the elimination policy (Remark~\ref{rem:qmab-improvement}); our contribution there is the matching lower bound.
Algorithm~\ref{alg:finite-qlb} is the heavy-tailed generalization of the design-based algorithm of \citet{liu2026qlb} for bounded rewards and recovers, rather than improves, their rate at $\alpha=1$; the compact-action $d^{3/2}$ at $\alpha=1$ likewise matches the bound obtained from \citet{hikima2024} \citep[Appendix~C]{liu2026qlb}, which concurrent work shows to be optimal in $d$ \citep{liu2026regret}, so the linear-bandit improvements lie in the range $\alpha<1$ (Remark~\ref{rem:qlb-improvement}).
The lower bounds rest on rare-event instances and a stopped-query hybrid bound, a mechanism different from the point-versus-interval argument of \citet{liu2026qlb}; Remark~\ref{rem:qlb-gaps} states the remaining dimension gaps.

Table~\ref{tab:comparison} summarizes the most closely related regret
bounds for classical and quantum heavy-tailed bandits, highlighting
our improvements in arm and dimension dependence.
We defer a detailed discussion of related work on classical heavy-tailed bandits,
quantum bandits, and the underlying mean-estimation techniques to
Appendix~\ref{sec:related-work}. All proofs are deferred to Appendix \ref{app:MABproof} and \ref{app:LinearProof}. We further extend the analysis to
bounded central moments in Appendix \ref{app:central}. More details of numerical experiments are in Appendix \ref{app:exp}.

\begin{table}[t]
  \centering
  \caption{
    Classical and quantum heavy-tailed regret bounds under
    $\E|Y_a|^{1+\alpha}\le u$.
    Every leading moment-dependent term should be understood as multiplied by
    $u^{1/(1+\alpha)}$; additive logarithmic terms are displayed explicitly. The bounds of \citet{tajdini2025} are stated under the central-moment
    condition $\E|Y_a-\mu(a)|^{1+\alpha}\le v$. Their upper bounds apply to
    our setting with $v=2^{1+\alpha}u$ by~\eqref{eq:moment-relations}, and
    their lower bounds are reported as stated in the original work.
   Entries labeled $\alpha=1$ are the bounded-reward bounds of
    \citet{liu2026qlb}, including the general-action upper bound obtained
    there (Appendix~C) from the analysis of \citet{hikima2024}; our bounds
    coincide with them at $\alpha=1$ up to logarithmic factors.  The
    general-action lower bound at $\alpha=1$ is the concurrent result of
    \citet{liu2026regret}.
  }
  \label{tab:comparison}
  \scriptsize
  \setlength{\tabcolsep}{5pt}
  \renewcommand{\arraystretch}{1.35}

  \begin{adjustbox}{max width=\linewidth}
    \begin{tabular}{@{}llcc@{}}
      \toprule
      \textbf{Setting} &                                             & \textbf{Classical} & \textbf{Quantum} \\
      \midrule

      \multirow{2}{*}{MAB}
                       & UB
                       & \(\widetilde O\!\left(
      K^{\frac{\alpha}{1+\alpha}}T^{\frac{1}{1+\alpha}}
      \right)\)
      \cite{bubeck2013,lee2020}
                       &
      \begin{tabular}[c]{@{}l@{}}
        \textit{Prior: }
        \(\widetilde O\!\left(KT^{\frac{1-\alpha}{1+\alpha}}\right)\)
        \cite{wu2023quantum} \\
        \textit{Prior ($\alpha{=}1$): }
        \(O\!\left(K\log(1+T/K)\right)\)
        \cite{liu2026qlb} \\
        \oursresult{
          \widetilde O\!\left(
          K^{\frac{2\alpha}{1+\alpha}}
          T^{\frac{1-\alpha}{1+\alpha}}
          +K\log T
          \right)}
      \end{tabular}
      \\

      \cmidrule(l){2-4}

                       & LB
                       & \(\widetilde\Omega\!\left(
      K^{\frac{\alpha}{1+\alpha}}
      T^{\frac{1}{1+\alpha}}
      \right)\)
      \cite{bubeck2013,lee2020}
                       &
      \begin{tabular}[c]{@{}l@{}}
        \textit{Prior ($\alpha{=}1$): }
        \(\Omega\!\left(K\log(1+T/K)\right)\)
        \cite{liu2026qlb} \\
        \oursresult{
          \Omega\!\left(
          K^{\frac{2\alpha}{1+\alpha}}
          T^{\frac{1-\alpha}{1+\alpha}}
          +K\log(T/K)
          \right)}
      \end{tabular}
      \\

      \midrule

      \multirow{2}{*}{\shortstack[l]{Finite-action linear\\ bandits $|\cA|=n$}}
                       & UB
                       & \(\widetilde O\!\left(
                          \sqrt d\,(\log n)^{\frac{\alpha}{1+\alpha}}
      T^{\frac{1}{1+\alpha}}
      \right)\)
      \cite{tajdini2025}
                       &
      \begin{tabular}[c]{@{}l@{}}
        \textit{Prior ($\alpha{=}1$): }
        \(\widetilde O\!\left(d\log T\log(nT)\right)\)
        \cite{liu2026qlb} \\
        \oursresult{
          \widetilde O\!\left(
          d^{\frac{1+3\alpha}{2(1+\alpha)}}
            (\log(nT))^{\frac{2\alpha}{1+\alpha}}
          T^{\frac{1-\alpha}{1+\alpha}}
          +d\log T\log(nT)
          \right)}
      \end{tabular}
      \\

      \cmidrule(l){2-4}

                       & LB
                       & \(\widetilde\Omega\!\left(
                          d^{\frac{\alpha}{1+\alpha}}
                          (\log n)^{\frac{\alpha}{1+\alpha}}
      T^{\frac{1}{1+\alpha}}
      \right)\)
      \cite{tajdini2025}
                       &
      \begin{tabular}[c]{@{}l@{}}
        \textit{Prior ($\alpha{=}1$): }
        \(\Omega\!\left(d\log(1+T/d)\right)\)
        \cite{liu2026qlb} \\
        \oursresult{
          \Omega\!\left(
          d^{\frac{2\alpha}{1+\alpha}}
          T^{\frac{1-\alpha}{1+\alpha}}
          +d\log(T/d)
          \right)}
      \end{tabular}
      \\

      \midrule

      \multirow{2}{*}{\shortstack[l]{General-action\\linear bandits}}
                       & UB
                       & \(\widetilde O\!\left(
      d^{\frac{1+3\alpha}{2(1+\alpha)}}
      T^{\frac{1}{1+\alpha}}
      \right)\)
      \cite{tajdini2025}
                       &
      \begin{tabular}[c]{@{}l@{}}
        \textit{Prior: }
        \(\widetilde O\!\left(
        d^2T^{\frac{1-\alpha}{1+\alpha}}
        \right)\)
        \cite{wu2023quantum} \\
        \textit{Prior ($\alpha{=}1$): }
        \(O\!\left(d^{3/2}\polylog T\right)\)
        \cite{hikima2024,liu2026qlb} \\
        \oursresult{
          \widetilde O\!\left(
          d^{\frac{1+5\alpha}{2(1+\alpha)}}
          T^{\frac{1-\alpha}{1+\alpha}}
          +d\log T
          \right)}
      \end{tabular}
      \\

      \cmidrule(l){2-4}

                       & LB
                       & \(\Omega\!\left(
      d^{\frac{2\alpha}{1+\alpha}}
      T^{\frac{1}{1+\alpha}}
      \right)\)
      \cite{tajdini2025}
                       &
      \begin{tabular}[c]{@{}l@{}}
        \textit{Prior ($\alpha{=}1$): }
        \(\Omega\!\left(d^{3/2}\log(1+T/d^{3/2})\right)\)
        \cite{liu2026regret} \\
        \oursresult{
          \Omega\!\left(
          d^{\frac{2\alpha}{1+\alpha}}
          T^{\frac{1-\alpha}{1+\alpha}}
          +d\log(T/d)
          \right)}
      \end{tabular}
      \\

      \bottomrule
    \end{tabular}
  \end{adjustbox}
\end{table}

\section{Problem Setting}\label{sec:model}
 In this section, we first introduce the heavy-tailed multi-armed and linear bandit models, and then formalize the quantum reward-oracle access model.
\subsection{Heavy-tailed bandits}

Fix a horizon $T\ge 1$, a tail parameter $\alpha\in(0,1]$, and a
moment bound $u>0$, all known to the learner.  Every action $a$ is
associated with a reward distribution $\nu_a$ on $\R$.  We write
$
  Y_a\sim\nu_a,
  \qquad
  \mu(a):=\E_{\nu_a}[Y_a],
$
where $Y_a$ denotes a generic random reward associated with action $a$.
Throughout the main paper, we impose the bounded raw-moment condition
\begin{equation}\label{eq:raw-moment}
  \E_{\nu_a}\!\left[|Y_a|^{1+\alpha}\right]\le u
  \qquad\text{for every action }a.
\end{equation}

For a generic random variable $Y\sim\nu$, define the corresponding
raw-moment class by
\begin{equation}\label{eq:raw-class}
  \cH_\alpha^{\rm raw}(u)
  :=
  \left\{
  \nu:
  |\E_\nu[Y]|\le 1,\
  \E_\nu[|Y|^{1+\alpha}]\le u
  \right\}.
\end{equation}
Thus, throughout the main paper, $\nu_a\in\cH_\alpha^{\rm raw}(u)$
for every action $a$.  The restriction $|\E_\nu[Y]|\le1$ normalizes
the range of expected rewards, whereas the second condition controls
the heaviness of the reward tails.  Uppercase symbols such as $Y_a$
and $Y_t$ denote random variables, while lowercase symbols such as
$y$ and $y_t$ denote their realized values.  The bounded
central-moment model and its different estimation interface are
deferred to Appendix \ref{app:central}.

\textbf{Heavy-tailed multi-armed bandits.}
The action set is $\cA=[K]$.  At each round $t\in[T]$, the learner
selects an action $a_t\in\cA$ using the information available before
round $t$.

Under the classical sampling model, the environment then generates a
fresh random reward $Y_t$ according to
\(
Y_t\mid(\mathcal F_{t-1},a_t=a)\sim\nu_a,
\E[Y_t\mid\mathcal F_{t-1},a_t=a]=\mu(a),
\)
where $\mathcal F_{t-1}$ denotes the interaction history before round
$t$.  The reward $Y_t$ is conditionally independent of the past given
$a_t$, and the learner observes its realized value $y_t\in\R$.

The quantum model studied in this paper replaces this classical
sampling step with coherent access to the action-specific quantum
reward oracle defined below.  The learner need not measure a classical
reward after each query; however, measuring the oracle's reward
register produces a realization $y\sim\nu_a$.  Each invocation of the
oracle associated with action $a$, or of its inverse, counts as one
bandit round labeled by $a$.

Let
\(
a^*\in\arg\max_{a\in\cA}\mu(a),
\mu^*:=\mu(a^*),
\Delta(a):=\mu^*-\mu(a).
\)
Since $|\mu(a)|\le1$, every suboptimal gap satisfies
$\Delta(a)\in[0,2]$.  We evaluate a policy by its expected
pseudo-regret
\begin{equation}\label{eq:mab-regret-definition}
  \Reg_T
  :=
  \E\!\left[
    \sum_{t=1}^T \Delta(a_t)
    \right],
\end{equation}
where the expectation is taken over all classical and quantum
randomness generated by the policy and its interaction with the reward
oracles.

\textbf{Heavy-tailed linear bandits.}
Let $\cA\subseteq\R^d$ be a known finite or compact action set satisfying
$\|a\|_2\le1$ for every $a\in\cA$.  We assume without loss of generality
that $\operatorname{span}(\cA)=\R^d$; otherwise, the problem can be
restricted to $\operatorname{span}(\cA)$ and $d$ replaced by its dimension.
When $\cA$ is finite, we write $n:=|\cA|$.

An unknown true parameter $\theta^*\in\R^d$ with
$\|\theta^*\|_2\le1$ determines the expected reward of each action
through the linear relation
\begin{equation}\label{eq:linear-mean}
  \mu(a)
  :=
  \E_{\nu_a}[Y_a]
  =
  a^\top\theta^*,
  \qquad a\in\cA,
\end{equation}
where each action-specific reward distribution satisfies
$\nu_a\in\cH_\alpha^{\rm raw}(u)$.  Apart from the linearity of their
means, the reward distributions may be heterogeneous across actions;
in particular, we do not assume an action-independent additive-noise
model.

At each round $t\in[T]$, the learner selects an action $a_t\in\cA$
using the information available before round $t$ and coherently accesses
the corresponding reward distribution through the quantum reward oracle
defined below.  Let
\(
a^*
\in
\arg\max_{a\in\cA}a^\top\theta^*,
\mu^*
:=
\mu(a^*)
=
(a^*)^\top\theta^*.
\)
The suboptimal gap of selecting action $a$ is
\(
\Delta(a)
:=
\mu^*-\mu(a)
=
(a^*-a)^\top\theta^*.
\)
Consequently, the expected pseudo-regret is
\begin{equation}\label{eq:linear-regret-definition}
  \Reg_T
  :=
  \E\!\left[
    \sum_{t=1}^T\Delta(a_t)
    \right]
  =
  \E\!\left[
    \sum_{t=1}^T
    (a^*-a_t)^\top\theta^*
    \right].
\end{equation}
This is the same performance criterion as in
\eqref{eq:mab-regret-definition}, specialized to linearly parameterized
mean rewards.



\subsection{Quantum reward-oracle model}
\label{subsec:quantum-oracle}

For each action $a\in\cA$, let $\Omega_a\subset\R$ denote the finite
support of its encoded reward distribution. Following
~\cite{wu2023quantum} and
~\cite{luo2026quantum}, we formulate quantum
access using finite-valued random variables. This is the standard
finite-precision quantum representation of a real-valued reward; for an
unbounded distribution, it can be interpreted as a sufficiently accurate
truncated and discretized representation.

For every $y\in\Omega_a$, define
\(
p_a(y)\coloneqq\Pr_{\nu_a}(Y_a=y).
\)
Quantum access to $\nu_a$ is provided through a unitary reward oracle
$\mathcal O_a$ satisfying
\begin{equation}\label{eq:oracle}
  \mathcal O_a\ket{0}\ket{0}
  =
  \sum_{y\in\Omega_a}
  \sqrt{p_a(y)}\,
  \ket{y}\ket{\psi_{a,y}},
\end{equation}
where the two occurrences of $\ket{0}$ are fixed reference states,
$\{\ket{y}:y\in\Omega_a\}$ is an orthonormal computational basis for
the reward register, and each auxiliary state is normalized:
\(
\langle\psi_{a,y}\mid\psi_{a,y}\rangle=1.
\)
The auxiliary states need not be mutually orthogonal. Measuring the
reward register of the state in \eqref{eq:oracle} returns a realized
reward value $y$ with probability $p_a(y)$ and therefore produces an
ordinary sample from $\nu_a$.

Equation \ref{eq:oracle} specifies the action of $\mathcal O_a$ only
on its reference input. A fixed unitary extension to the orthogonal
complement is taken as part of the oracle instance. The learner is
given black-box access to both $\mathcal O_a$ and its inverse
$\mathcal O_a^\dagger$.
At each query round, the learner selects an action $a$ classically and
applies either $\mathcal O_a$ or $\mathcal O_a^\dagger$.

\section{Quantum Heavy-tailed Multi-Armed Bandits}\label{sec:mab}
We first derive a minimax regret lower bound via rare-event quantum testing, and then show that a phased-elimination policy matches its leading dependence on \(K\) and \(T\) up to logarithmic factors.
\subsection{Minimax lower bound}
\label{subsec:mab-lower}

We first establish a minimax regret lower bound for quantum
multi-armed bandits (QMAB) under the bounded raw-moment condition.

\begin{theorem}[Minimax lower bound for raw-moment QMAB]
  \label{thm:mab-lower}
  There exist universal constants $c,C>0$ such that, for every
  $\alpha\in(0,1]$, $u>0$, $K\ge2$, and $T\ge CK$,
  \begin{align}
     & \inf_{\mathsf{Alg}}
    \sup_{\boldsymbol{\nu}\in
      (\cH_{\alpha}^{\rm raw}(u))^K}
    \Reg_T(\mathsf{Alg},\boldsymbol{\nu})
     & \ge
    c\Bigg[
       T\min\!\left\{
       1,\,
       u^{\frac{1}{1+\alpha}}
       \left(\frac{K}{T}\right)^{\frac{2\alpha}{1+\alpha}}
       \right\}
       +
       \min\!\left\{1,u^{\frac{1}{1+\alpha}}\right\}
       K\log\frac{T}{K}
       \Bigg].
    \label{eq:mab-minimax-lower}
  \end{align}
  Here the supremum ranges over valid arm-wise quantum reward-oracle
  instances whose reward distributions belong to
  $\cH_{\alpha}^{\rm raw}(u)$.
  Consequently, in the non-saturated regime, the polynomial
  heavy-tail term is
  $
    \Omega\!\left(
    u^{\frac{1}{1+\alpha}}
    K^{\frac{2\alpha}{1+\alpha}}
    T^{\frac{1-\alpha}{1+\alpha}}
    \right).
  $
  If $u$ is bounded below by a positive universal constant, the second
  term in the above result implies
  $\Omega(K\log(T/K))$.
\end{theorem}
\begin{proof}[\textbf{Proof sketch}]
  The proof combines a rare-event quantum testing lower bound with a
  bandit-to-testing reduction.

  We first consider the two reward distributions 
$
  P_-=(1-p/2)\delta_0+(p/2)\delta_B,$ and $
  P_+=(1-p)\delta_0+p\delta_B
$ where $ B=(u/(2p))^{1/(1+\alpha)}$
  . Both distributions belong to
  $\cH_\alpha^{\rm raw}(u)$, and their means are separated by
  $\Delta=\Theta\!\left(
    u^{1/(1+\alpha)}p^{\alpha/(1+\alpha)}
    \right)$. For the canonical unitary
  extensions of their reward oracles, the corresponding rotation angles
  differ by $\Theta(\sqrt p)$, and hence their operator-norm distance is
  $\Theta(\sqrt p)$. Applying the stopped-query hybrid bound in
  \Cref{lem:stopped-hybrid} shows that every adaptive constant-error test
  requires $\Omega(p^{-1/2})$ expected oracle queries under $P_-$. Rewriting
  $p$ in terms of the mean separation $\Delta$ gives precisely the
  quantum mean-testing lower bound in \Cref{thm:mean-lower}, namely
  $\Omega\!\left(
    u^{1/(2\alpha)}
    \Delta^{-(1+\alpha)/(2\alpha)}
    \right)$ expected queries.

  We then embed this testing problem into a $K$-armed bandit family.
  One reference action has deterministic reward $3pB/4$, while the other
  $K-1$ candidate actions follow $P_-$ under the \emph{null} instance. Under
  \emph{alternative} $a$, only candidate action $a$ is changed from $P_-$ to
  $P_+$. The reference action is optimal under the null, action $a$ is
  optimal under alternative $a$, and the smallest relevant gap is
  $g= \Delta / 2$ as recorded in \eqref{eq:g-def}.

  The one-sided reduction in \Cref{lem:bandit-test} formalizes the
  regret-to-testing argument. If a policy has worst-case regret
  $M\le cTg$, then thresholding the number $N_a(T)$ of queries assigned
  to candidate action $a$ at $T/2$ distinguishes the null instance from
  alternative $a$ with constant error. Combining this test with
  \Cref{thm:mean-lower} forces
  $\E_0N_a(T)=\Omega\!\left(
    u^{1/(2\alpha)}
    g^{-(1+\alpha)/(2\alpha)}
    \right)$ for every candidate action. Summing these query requirements
  under the null instance gives the two-branch regret lower bound of $\Omega\!\left(\min\left\{Tg,\;K u^{1/(2\alpha)}g^{1-\frac{1+\alpha}{2\alpha}}\right\}\right)$ in
  \eqref{eq:two-branch}. If instead $M>cTg$, its first branch already
  holds.

  Balancing the two branches of \eqref{eq:two-branch} gives
  $g\asymp
    u^{1/(1+\alpha)}(K/T)^{2\alpha/(1+\alpha)}$, as stated in
  \eqref{eq:g-opt}. Substitution yields the polynomial term in
  \eqref{eq:mab-minimax-lower}. When this choice of $g$ exceeds the
  constant range permitted by the construction, fixing $g$ at a
  sufficiently small constant gives the saturated lower bound
  $\Omega(T)$.

  The logarithmic term follows from a separate hard family rather than
  from the preceding rare-event construction. Specifically, scaling the
  bounded-reward point-versus-interval construction of
  \citet{liu2026qlb} by
  $\min\{1,u^{1/(1+\alpha)}\}$ gives
  $\Omega\!\left(
    \min\{1,u^{1/(1+\alpha)}\}K\log(T/K)
    \right)$ regret while preserving the raw-moment constraint. Since the
  maximum of two valid lower bounds is at least half their sum, combining
  the polynomial and logarithmic constructions proves
  \eqref{eq:mab-minimax-lower}.
\end{proof}

\subsection{Algorithms and Improved Regret Bounds}
\label{subsec:qmab-upper}

\begin{algorithm}[htb]
  \caption{Quantum heavy-tailed successive elimination for MAB}
  \label{alg:qmab-elimination}
  \small
  \textbf{Input:} horizon $T$, confidence $\delta$, actions $[K]$, tail index
  $\alpha$, and raw-moment scale $u$.
  \begin{enumerate}
    \item Set $\cV_1\leftarrow[K]$, $N\leftarrow0$, and
          $\eps_\ell\leftarrow2^{-\ell}$ for $\ell\ge1$.
    \item For phase $\ell=1,2,\ldots$, set
          $\delta_\ell\leftarrow\delta/[2K(\ell+1)^2]$.
     \item  Compute  $
            q_\ell\leftarrow Q_{\rm raw}(\eps_\ell,\delta_\ell;u) 
          $ from \Cref{lem:qtme}.
    \item If $N+|\cV_\ell|q_\ell>T$, stop the phased procedure.
    \item For every $a\in\cV_\ell$, run the corresponding quantum mean estimator
          with deterministic cap $q_\ell$ and obtain $\widehat\mu_\ell(a)$; update
          $N\leftarrow N+|\cV_\ell|q_\ell$.
    \item Put $\widehat\mu_\ell^{\max}\leftarrow
            \max_{a\in\cV_\ell}\widehat\mu_\ell(a)$ and retain
          \[
            \cV_{\ell+1}\leftarrow
            \{a\in\cV_\ell:
            \widehat\mu_\ell(a)\ge\widehat\mu_\ell^{\max}-2\eps_\ell\}.
          \]
  \end{enumerate}
  If at least one phase is completed, choose an action maximizing the last
  available estimate over the current active set; otherwise choose any action in
  $[K]$.  Query that action for every remaining round.
\end{algorithm}

Our upper bound combines the raw-moment quantum truncated mean
estimator (QTME) of ~\cite{wu2023quantum} with a standard phased-elimination
scheme.
We defer the estimator statement,
and complete proof to Appendix~\ref{app:qmab-upper}.

\begin{theorem}[Improved regret for raw-moment QMAB]
  \label{thm:mab-upper}
  For every $\alpha\in(0,1]$, $u>0$, $K\ge2$, and $T\ge K$,
  Algorithm~\ref{alg:qmab-elimination}, with failure probability
  $\delta=T^{-2}$, satisfies
  \[
    \Reg_T
    =
    \widetilde O\!\left(
    u^{\frac{1}{1+\alpha}}
    K^{\frac{2\alpha}{1+\alpha}}
    T^{\frac{1-\alpha}{1+\alpha}}
    +
    K\log T
    \right)
  \]
  under the raw-moment condition
  $\E|Y_a|^{1+\alpha}\le u$ for every action $a\in[K]$.
  Together with Theorem~\ref{thm:mab-lower}, the polynomial term is
  minimax optimal in its dependence on $u$, $K$, and $T$.
\end{theorem}

\begin{remark}[Source of the improvement over \cite{wu2023quantum}.]
  \label{rem:qmab-improvement}
\cite{wu2023quantum} proved the regret bound $\widetilde O(u^{1/(1+\alpha)}KT^{(1-\alpha)/(1+\alpha)})$ using the same raw-moment quantum mean estimator, so the improvement does not stem from a sharper estimator. Instead, it comes from retaining the global coupling among the query budgets assigned to different actions.
  In the analysis of
  \cite{wu2023quantum}, the contribution of each action is bounded separately using
  its individual worst-case budget, after which the resulting bounds are
  summed over all $K$ actions. This produces the linear factor $K$.
  Our analysis instead uses the total-budget constraint across
  all active actions before bounding regret. Equivalently, if $M_a$
  denotes the final doubling level associated with action $a$, the global
  constraint $\sum_a 2^{M_a}\lesssim T$ and concavity imply
  $\sum_a(2^{M_a})^{(1-\alpha)/(1+\alpha)}
    \le
    K^{2\alpha/(1+\alpha)}
      (\sum_a2^{M_a})^{(1-\alpha)/(1+\alpha)}$.
  This yields the factor
  $K^{2\alpha/(1+\alpha)}T^{(1-\alpha)/(1+\alpha)}$ directly.
  Consequently, for every $\alpha\in(0,1)$, the polynomial term improves
  the previous bound by a factor
  $K^{(1-\alpha)/(1+\alpha)}$, without changing its dependence on $u$
  or its exponent in $T$. At $\alpha=1$, this factor equals one, and both
  bounds reduce to the same near-linear dependence on $K$, up to
  logarithmic factors.
  {The concavity step uses only the relation
  $\Delta_a\lesssim u^{1/(1+\alpha)}N_a^{-2\alpha/(1+\alpha)}$ between the
  gap and the final budget $N_a$ of a suboptimal action on the good event,
  with $\sum_aN_a\le T$ (Appendix~\ref{app:qmab-upper}).  The proof of
  Theorem~4 of \citet{wu2023quantum} already records
  $\sum_i(2^{M_i+1}-1)\le T$ and then bounds each $2^{M_i}$ by $T$; applying
  the concavity step there instead gives the same rate for their algorithm.
  Elimination is used here only as the template shared with
  Section~\ref{sec:qlb}.}
\end{remark}

\section{Quantum Heavy-tailed Linear Bandits}
\label{sec:qlb}

We next study quantum linear bandits with bounded raw
$(1+\alpha)$-moments.  We first establish lower bounds and then
present improved regret guarantees for finite and general action sets.

\subsection{Lower bounds}
\label{subsec:qlb-lower}

The rare-event testing construction developed for multi-armed bandits
also yields hard linear-bandit instances.  Importantly, the reduction
requires only $d$ linearly independent actions and therefore does not
obtain its dimension dependence from a large action-set cardinality.



\begin{theorem}[Quantum linear-bandit lower bounds]
\label{thm:qlb-lower}
There exist universal constants $c,C>0$ such that, for every
$d\ge2$ and $T\ge Cd$, there exists a finite action set
$\cA_{\mathrm{fin}}=\{a_1,\ldots,a_d\}\subset\R^d$ for which every
quantum linear-bandit policy satisfies
\[
    \Reg_T
    \ge
    c\left[
        T\min\!\left\{
            1,\,
            u^{\frac{1}{1+\alpha}}
            \left(\frac{d}{T}\right)^{\frac{2\alpha}{1+\alpha}}
        \right\}
        +
        \min\!\left\{1,u^{\frac{1}{1+\alpha}}\right\}
        d\log\!\left(\frac{T}{d}\right)
    \right].
\]
The same bound holds for the specific compact infinite action set
$
    \cA_{\mathrm{ray}}
    :=
    \bigcup_{i=1}^d\{t a_i:t\in[0,1]\}.
$
\end{theorem}

\begin{proof}[\textbf{Proof sketch.}]
Let $P_-$ and $P_+$ be the rare-event distributions defined in
\eqref{eq:two-distributions}.  Their means differ by
$\Delta=\Theta\!\left(
  u^{1/(1+\alpha)}p^{\alpha/(1+\alpha)}
  \right)$, while their canonical reward oracles have operator-norm
separation $\Theta(\sqrt p)$.  The stopped-query hybrid argument in
Lemma~\ref{lem:stopped-hybrid} therefore implies the
constant-confidence mean-testing lower bound of
Theorem~\ref{thm:mean-lower}: distinguishing the two distributions
requires
$\Omega\!\left(
  u^{1/(2\alpha)}
  \Delta^{-(1+\alpha)/(2\alpha)}
  \right)$ expected queries.
To embed the resulting bandit family, let
$a_1=e_1$ and
$a_i=\frac{2}{3}e_1+\frac{\sqrt5}{3}e_i$ for
$i=2,\ldots,d$.  Under the null parameter, $a_1$ is the unique optimal
action and every other action has distribution $P_-$.  Under alternative
$i$, only the distribution of $a_i$ changes to $P_+$.  These mean vectors
are realized by the linear parameters
$\theta^{(0)}=\frac{3pB}{4}e_1$ and
$\theta^{(i)}=\theta^{(0)}+\frac{3pB}{2\sqrt5}e_i$.
Consequently, Lemma~\ref{lem:bandit-test} applies with $K=d$ and gives
\[
  \Reg_T
  =
  \Omega\!\left(
  \min\!\left\{
  Tg,\,
  d\,u^{\frac{1}{2\alpha}}
  g^{1-\frac{1+\alpha}{2\alpha}}
  \right\}
  \right),
\]
where $g$ is the gap between the reference action and each candidate.
Balancing the two terms gives
$g\asymp
  u^{1/(1+\alpha)}(d/T)^{2\alpha/(1+\alpha)}$ and proves the polynomial
term.  The bounded-reward construction of
\cite{liu2026qlb}, which belongs to our raw-moment class after constant
rescaling, supplies the additive $\Omega(d\log(T/d))$ term.

For the infinite-action statement, we radially extend the construction
to
$\cA_{\mathrm{ray}}=\bigcup_{i=1}^d\{t a_i:t\in[0,1]\}$.
A query at $t a_i$ has oracle separation at most
$O(\sqrt{tp})\le O(\sqrt p)$, so selecting an interior point of a ray
cannot reveal more information than selecting its endpoint.  The same
stopped-query and bandit-to-testing arguments therefore apply after
counting all queries made on each ray.  Complete constructions and
moment checks are deferred to Appendix~\ref{app:qlb-lower}.
\end{proof}

\begin{remark}[Dimension gaps and what the lower bounds do not capture]
  \label{rem:qlb-gaps}
  Theorem~\ref{thm:qlb-lower} is the $d$-armed bound of
  Theorem~\ref{thm:mab-lower} embedded in $d$ dimensions.  Against the
  leading terms of Theorem~\ref{thm:qlb-upper} it leaves a gap of
  $d^{(1-\alpha)/(2(1+\alpha))}$ for finite action sets, which vanishes at
  $\alpha=1$, where for $n=\mathrm{poly}(d)$ the finite-action bound matches
  $\Omega(d\log(T/d))$ up to logarithmic factors \citep{liu2026qlb}; this
  exponent is exactly the gap left open classically by \citet{tajdini2025}
  ($\sqrt d$ versus $d^{\alpha/(1+\alpha)}$).  For compact sets the gap is
  $\sqrt d$.  At $\alpha=1$ it is closed by concurrent work:
  \citet{liu2026regret} prove $\Omega(d^{3/2}\log(1+T/d^{3/2}))$ for bounded
  rewards, which belong to our class, so Theorem~\ref{thm:qlb-upper} is
  minimax optimal in $d$ at $\alpha=1$ up to logarithmic factors; for
  $\alpha<1$ the gap remains.  Proposition~\ref{prop:hypercube} shows that
  the hypercube instances which separate linear from $d$-armed bandits
  classically \citep{tajdini2025} yield, under the stopped-query hybrid
  argument, exactly the rate of Theorem~\ref{thm:qlb-lower}: the hybrid bound
  is linear in the per-query perturbation, so the $1/\sqrt d$ dilution of the
  per-coordinate signal is matched by that of the per-coordinate regret,
  whereas the classical Kullback--Leibler divergence is quadratic.  A
  separation thus requires a different construction or technique;
  \citet{liu2026regret} obtain one at $\alpha=1$ through a spherical cap, on
  which gaps are quadratic in the distance to the optimal action, and a
  posterior Fisher-information bound (see Appendix~\ref{app:hypercube} for
  the expected heavy-tailed extension).
\end{remark}

\subsection{Algorithms and improved regret bounds}
\label{subsec:qlb-upper}
This subsection develops algorithms and upper bounds for quantum heavy-tailed linear bandits with finite and general action sets.

Our algorithms follow a common design-based elimination template.  In
phase $\ell$, with target accuracy $\epsilon_\ell=2^{-\ell}$ and active
set $\cV_\ell$, we compute an approximate $G$-optimal design
$\pi_\ell$ supported on $O(d_\ell)$ actions, where
$d_\ell=\dim(\operatorname{span}(\cV_\ell))$.  Writing
\(
M_\ell
=
\sum_{a_i\in S_\ell}
\pi_\ell(a_i)a_i a_i^\top,
\gamma_{\ell,i}(a)
=
\pi_\ell(a_i)a_i^\top M_\ell^+a,
\)
the design guarantees
\(
a=\sum_{a_i\in S_\ell}\gamma_{\ell,i}(a)a_i,
\sum_{a_i\in S_\ell}
\frac{\gamma_{\ell,i}(a)^2}{\pi_\ell(a_i)}
\lesssim d_\ell .
\)
The algorithm estimates only the rewards of the support actions,
reconstructs the mean of every active action, and eliminates actions
whose predicted means are more than $2\epsilon_\ell$ below the predicted
maximum.  The two action-set regimes require different reconstruction
arguments.

\textbf{Finite action sets.}
\begin{algorithm}[t]
  \caption{Finite-action heavy-tailed quantum linear elimination}
  \label{alg:finite-qlb}
  \small
  \textbf{Input:} finite $\cA\subseteq\R^d$, $n=|\cA|$, horizon $T$,
  confidence $\delta$, $\alpha$, and raw-moment scale $u$.
  \begin{enumerate}
    \item Set $\cV_1\leftarrow\cA$, $N\leftarrow0$, and
          $L_T\leftarrow\lceil\log_2T\rceil$.
    \item For $\ell=1,\ldots,L_T$, set $\eps_\ell=2^{-\ell}$ and
          $H_\ell\leftarrow\lceil C\log(2n(\ell+1)^2/\delta)\rceil$.
    \item Compute $(S_\ell,\pi_\ell,M_\ell)$ from
          \Cref{lem:g-design}; form \eqref{eq:finite-allocation-raw}.
    \item Let $C_\ell$ be $H_\ell$ times the deterministic timeout cap of one
          replicate.  If $N+C_\ell>T$, stop the phased procedure.
    \item Run $H_\ell$ independent, timeout-protected replicates.  For every
          $a\in\cV_\ell$, let $\widehat\mu_\ell(a)$ be the median of its reconstructed
          predictions.  Update $N\leftarrow N+C_\ell$.
    \item Put $\widehat\mu_\ell^{\max}=\max_{a\in\cV_\ell}
            \widehat\mu_\ell(a)$ and set
          \[
            \cV_{\ell+1}=\{a\in\cV_\ell:
            \widehat\mu_\ell(a)\ge\widehat\mu_\ell^{\max}-2\eps_\ell\}.
          \]
  \end{enumerate}
  Use an action maximizing the last completed-phase estimate for all remaining
  rounds; if no phase completed, use any action in $\cA$.
\end{algorithm}
For finite $\cA$, we use independent, unbiased raw-moment quantum mean
estimates on the design support.  The query budget assigned to support
action $a_i$ is proportional to $\sqrt{\pi_\ell(a_i)}$.  This allocation,
together with the von Bahr--Esseen inequality, controls the
$(1+\alpha)$-moment of the reconstruction error
$
  \widetilde\mu_\ell(a)-\mu(a)
  =
  \sum_{a_i\in S_\ell}
  \gamma_{\ell,i}(a)
  \bigl(\widehat\mu_\ell(a_i)-\mu(a_i)\bigr).
$
Each reconstruction is initially accurate with constant probability.
Independent timeout-protected repetitions followed by action-wise
medians provide simultaneous accuracy over all $n=|\cA|$ actions.  The
complete estimator interface, query allocation, and phased algorithm
appear in Appendix~\ref{app:finite-qlb}.

\textbf{General action sets.} We assume access to two computational oracles on every active set $\mathcal{V}\subseteq\mathcal A$ from Algorithm \ref{alg:general-qlb}, each of which is $\mathcal A$ intersected with finitely many halfspaces. The design oracle returns a support $S\subseteq \mathcal{V}$ with $|S|\le c_0\dim\mathrm{span}(\mathcal{V})$ and weights $\pi$ satisfying \eqref{eq:dimension-design}. The linear-optimization oracle returns $\arg\max_{a\in V}a^\top\theta$ for any $\theta\in\mathbb R^d$. Neither oracle makes reward queries. When $\mathcal A$ is convex, each active set is convex and linear optimization reduces to a convex program; the design oracle, which involves maximizing a quadratic form over $\mathcal{V}$, is treated as a primitive.
\begin{algorithm}[t]
  \caption{General-action heavy-tailed quantum linear elimination}
  \label{alg:general-qlb}
  \small
  \textbf{Input:} compact $\cA\subseteq\R^d$, horizon $T$, confidence $\delta$,
  $\alpha$, raw-moment scale $u$, and design and linear-optimization oracles.
  \begin{enumerate}
    \item Set $\cV_1\leftarrow\cA$, $N\leftarrow0$, and
          $L_T\leftarrow\lceil\log_2T\rceil$.
    \item For $\ell=1,\ldots,L_T$, set $\eps_\ell=2^{-\ell}$ and compute
          $(S_\ell,\pi_\ell,M_\ell)$ from \Cref{lem:g-design}.
    \item Estimate each support mean to accuracy \eqref{eq:general-support-accuracy}
          and failure probability $\delta/[2|S_\ell|(\ell+1)^2]$.  Before starting,
          stop the phased procedure if the deterministic query cap exceeds the
          remaining horizon.
    \item Form the linear predictor
          \[
            \widetilde\mu_\ell(a)=
            \sum_{a_i\in S_\ell}\pi_\ell(a_i)
            a_i^\top M_\ell^+a\,\widehat\mu_\ell(a_i).
          \]
          Use the optimization oracle to compute
          $\widetilde\mu_\ell^{\max}=\max_{a\in\cV_\ell}
            \widetilde\mu_\ell(a)$ and retain
          \[
            \cV_{\ell+1}=\{a\in\cV_\ell:
            \widetilde\mu_\ell(a)\ge
            \widetilde\mu_\ell^{\max}-2\eps_\ell\}.
          \]
  \end{enumerate}
  Use an empirical maximizer from the last completed phase for the remaining
  rounds; if no phase completed, use any action in $\cA$.
\end{algorithm}

For a compact, possibly infinite action set, an action-wise median and
union bound are unavailable.  Instead, we estimate each of the
$O(d_\ell)$ support means with high probability to accuracy
$\epsilon_\ell/\sqrt{d_\ell}$.  On this support-level event, the design
identity and Cauchy--Schwarz give
$
  \sup_{a\in\cV_\ell}
  \left|
  \widetilde\mu_\ell(a)-\mu(a)
  \right|
  \lesssim
  \sqrt{d_\ell}\,
  \max_{a_i\in S_\ell}
  \left|
  \widehat\mu_\ell(a_i)-\mu(a_i)
  \right|
  \le \epsilon_\ell.
$
This is a deterministic uniform reconstruction bound once the support
estimates are accurate.  It controls the entire compact active set
without a covering argument or a union bound over actions.  The complete
algorithm is given in Appendix~\ref{app:general-qlb}.

\begin{theorem}[Improved quantum linear-bandit regret]
  \label{thm:qlb-upper}
  Under the bounded raw-moment condition, the following guarantees hold.

  \begin{enumerate}[leftmargin=*]
    \item If $\cA\subset\R^d$ is finite with $n=|\cA|$, the
          finite-action elimination algorithm (Algorithm \ref{alg:finite-qlb}) satisfies
          \[
            \Reg_T
            =
            \widetilde O\!\left(
            u^{\frac{1}{1+\alpha}}
            d^{\frac{1+3\alpha}{2(1+\alpha)}}
              (\log(nT))^{\frac{2\alpha}{1+\alpha}}
            T^{\frac{1-\alpha}{1+\alpha}}
            +
            d\log T\log(nT)
            \right).
          \]
          The displayed dependence on $n$ is not absorbed into the
          $\widetilde O$ notation.

    \item 
    If $\cA\subset\R^d$ is compact, then, given access to a
          small-support approximate $G$-design oracle and a linear-optimization
          oracle over each active set, the general-action elimination algorithm (Algorithm \ref{alg:general-qlb})
          satisfies
          \[
            \Reg_T
            =
            \widetilde O\!\left(
            u^{\frac{1}{1+\alpha}}
            d^{\frac{1+5\alpha}{2(1+\alpha)}}
            T^{\frac{1-\alpha}{1+\alpha}}
            +
            d\log T
            \right).
          \]
          This guarantee is independent of the cardinality and covering numbers
          of $\cA$.
  \end{enumerate}
\end{theorem}

\begin{remark}[Improvement and source of the gains]
  \label{rem:qlb-improvement}
  The outer phased-elimination framework and $G$-optimal design are
  standard; our contribution lies in adapting their estimation and
  reconstruction steps to quantum heavy-tailed rewards.  For finite action
  sets, design-matched query allocation and $(1+\alpha)$-moment aggregation
  avoid the worst-case absolute-error accumulation incurred by applying a
  high-probability scalar estimator separately to every support action.
  For general action sets, estimating only $O(d)$ support actions and using
  deterministic uniform reconstruction avoids discretizing the action set.
 {The general-action guarantee improves the $\widetilde O(d^2T^{(1-\alpha)/(1+\alpha)})$ bound of \citet{wu2023quantum} over its range $\alpha\in[1/3,1]$ and extends the guarantee to $\alpha\in(0,1/3)$.}
  At $\alpha=1$, the leading term becomes $\widetilde O(d^{3/2})$. Since bounded rewards in $[-1,1]$ satisfy $E|Y_a|^2\le 1$, this setting contains the bounded-reward model of \citet{wan2023}. {Our guarantee improves their $O(d^2\,\mathrm{polylog}\,T)$ general-action regret by $\sqrt d$ given the oracles and matches the $O(d^{3/2}\,\mathrm{polylog}\,T)$ bound that the analysis of \citet{hikima2024} yields for linear kernels \citep[Appendix~C]{liu2026qlb}; the improvement over prior work is thus in the range $\alpha<1$.}
  In the finite-action case, the leading dimension dependence
  reduces to $d$ at $\alpha=1$, up to the displayed logarithmic dependence
  on $n$ and $T${, the rate of the design-based algorithm of
  \citet{liu2026qlb}, from which Algorithm~\ref{alg:finite-qlb} inherits
  the small-support design, the allocation $q_i\propto\sqrt{\pi(a_i)}$, the
  shared timeout and the action-wise median; new for $\alpha<1$ are the
  exponents in \eqref{eq:finite-allocation-raw}, the von Bahr--Esseen
  aggregation of Lemma~\ref{lem:finite-fixed-action} and the unbiased
  interface of Lemma~\ref{lem:raw-unbiased}.  A sharper analysis of a UCB-type algorithm such as that of
  \citet{wu2023quantum} can plausibly give the compact-action rate, which
  needs only high-probability estimates of accuracy
  $\epsilon_\ell/\sqrt{d_\ell}$ \citep[Appendix~C]{liu2026qlb}.  The
  finite-action rate relies instead on independent unbiased estimates on a
  fixed design support aggregated through their $(1+\alpha)$-moment;
  high-probability support estimates incur a $\sqrt d$ loss from worst-case
  error propagation through the prediction weights, as
  \citet[Section~5]{liu2026qlb} show for their QMC-based variant at
  $\alpha=1$, so this part of the improvement is algorithmic.}

\end{remark}

\section{Experiments}\label{sec:experiments}
We complement our theoretical analysis with synthetic experiments across
multi-armed and linear bandit settings.  Our evaluation examines how tail
heaviness, problem scale, and the feedback model affect finite-horizon
performance, with further details and additional results deferred to Appendix \ref{app:exp}.
\begin{figure}[thb]
  \centering
  \includegraphics[width=\linewidth]{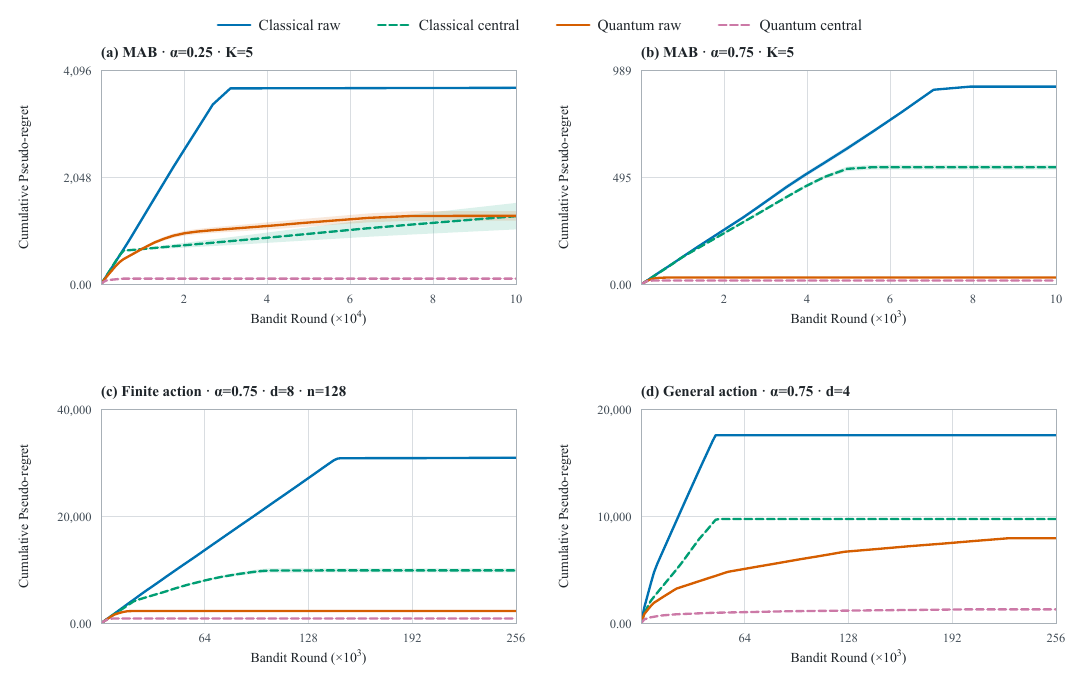}
  \caption{Cumulative pseudo-regret of classical and quantum phased elimination algorithms under Pareto distribution.}
  \label{fig:expMain}
\end{figure}

\textbf{Synthetic bandit instances.}
We consider stochastic MABs, finite-action linear bandits, and
general-action linear bandits with rewards
$Y_t=\mu(a_t)+\xi_t$, where $\mu(a)=\mu_a$ for MABs and
$\mu(a)=a^\top\theta^\star$ for linear bandits.
The noise follows a symmetric Pareto distribution with shape
$1.5+\alpha$, scaled so that
$\mathbb{E}|\xi_t|^{1+\alpha}=0.25$,
for $\alpha\in\{0.25,0.5,0.75,1\}$.
Figure~\ref{fig:expMain} presents representative MAB instances with $K=5$,
a finite-action instance with $d=8$ and $n=128$, and a
general-action instance on $\mathcal A=[-1/2,1/2]^4$. To cover a range of dimensions, a complementary finite-action instance with $d=2$ is reported for all $\alpha\in\{0.25,0.5,0.75,1\}$ in Figure \ref{fig:FinitePareto} of Appendix \ref{app:exp}. 
Complete instance specifications and additional parameter sweeps
are provided in Appendix \ref{app:exp}.

\textbf{Experimental settings and metric.}
We compare \textsc{Classical Raw} (CR),
\textsc{Classical Central} (CC), \textsc{Quantum Raw} (QR),
and \textsc{Quantum Central} (QC).
All variants share phased elimination with
$\epsilon_\ell=2^{-\ell}$ and $\delta=0.05$.
Linear-bandit experiments use approximate G-optimal designs
with tolerance $0.1$ and linear reconstruction.
Classical variants use truncation or median-of-means;
quantum variants emulate the QTME/QHTME query rates using
independent uniform errors within prescribed accuracy intervals.
Raw and central variants use moment bounds $u$ and $v$,
respectively.
Each nominal oracle query is charged as one bandit round.
{The experiments thus compare certified query-complexity rates under
emulated estimators within one elimination policy and make no claim about a
hardware implementation.}
We report cumulative pseudo-regret computed from the true action
means and the number of rounds assigned to each action.
Curves show averages over 500 repetitions for MABs and
200 repetitions for linear bandits, with shaded regions
representing pointwise 95\% normal confidence intervals.

\textbf{Results.}
Figure~\ref{fig:expMain} illustrates how estimation access and moment assumptions
affect finite-horizon regret.
For the heavily tailed MAB instance in panel~(a), QC achieves the
lowest regret, while QR improves over CR but remains close to CC.
At $\alpha=0.75$, both quantum variants outperform both classical
baselines in the MAB, finite-action, and general-action instances
shown in panels~(b)--(d).
QC performs best in all four panels.
For linear bandits, the results illustrate how lower estimation
costs can benefit design-based exploration and reward reconstruction.
The piecewise growth and plateaus are consistent with
complete-phase budget constraints.

\section{Conclusion}
We studied stochastic multi-armed and linear bandits with heavy-tailed rewards under quantum reward-oracle access. For multi-armed bandits, we established matching regret upper and lower bounds up to logarithmic factors, characterizing the optimal dependence on the number of arms and the query budget. For linear bandits, we improved the dimension dependence across the full moment range considered in this work. Our finite-action guarantees exploit the size of the action set, while our general-action guarantees remain independent of its cardinality under the stated design and optimization oracle assumptions. We also established complementary lower bounds for finite and compact infinite action sets. Simulations illustrate how moment assumptions and design allocations affect finite-horizon performance.

\subsection*{AI use statement}


In this work, we used generative AI tools for polishing the draft, 
assistance with \LaTeX{} formatting, and debugging the simulation code. 
Additionally, we used generative AI tools to obtain feedback on the
presentation of an earlier draft.
We have reviewed all AI-assisted work. 
We take responsibility for the final content of this work, including text,
claims or artifacts produced with the aid of generative AI.


\subsection*{Ethics statement}

This work is primarily theoretical. It studies the statistical limits of
learning from heavy-tailed rewards under quantum oracle access, and it
evaluates the proposed algorithms only on synthetic bandit instances generated
from known distributions (Section~\ref{sec:experiments} and
Appendix~\ref{app:exp}). The study involves no human subjects, personal or
sensitive data, or real-world datasets, and it releases no data. We are not
aware of direct negative societal impacts specific to this work beyond those
generally associated with advances in sequential decision-making and quantum
algorithms. 

\subsection*{Reproducibility statement}

For the theoretical results, the problem setting, moment conditions, and
quantum reward-oracle model are stated in Section~\ref{sec:model}, with the
oracle access model formalized in Section~\ref{subsec:quantum-oracle}. Complete
proofs of the multi-armed bandit lower and upper bounds
(Theorems~\ref{thm:mab-lower} and~\ref{thm:mab-upper}) appear in
Appendix~\ref{app:MABproof}. Complete proofs of the linear-bandit lower and
upper bounds (Theorems~\ref{thm:qlb-lower} and~\ref{thm:qlb-upper}),
including the design lemma (Lemma~\ref{lem:g-design}), appear in
Appendix~\ref{app:LinearProof}. The central-moment extension is proved in
Appendix~\ref{app:central}. The quantum mean-estimation primitives we use are
taken from prior work, and their exact interfaces are stated in
Lemmas~\ref{lem:qtme}, \ref{lem:raw-unbiased}, \ref{lem:qhtme},
and~\ref{lem:quht}. The derivation of the raw-moment unbiased interface is
given in Appendix~\ref{app:central-raw-corollary}. Pseudocode for all
algorithms is provided in Algorithms~\ref{alg:qmab-elimination},
\ref{alg:finite-qlb}, \ref{alg:general-qlb}, and~\ref{alg:central-qhtme}.
For the experiments, Appendix~\ref{app:exp} specifies all bandit instances,
noise distributions, horizons, budget constants, numbers of repetitions, and
the construction of confidence intervals. 


\subsubsection*{Acknowledgments}
Y.~Wu and V.~Y.~F.~Tan are supported by a Singapore Ministry of Education AcRF Tier~2 grant \mbox{(A-8004062-00-00)}.  V.~Y.~F.~Tan is also supported by a Singapore National Research Foundation Investigatorship \mbox{(NRF-NRFI11-2026-0005)}. X.~Wang is supported in part by the RGC JRFS2526-4S06. We thank the anonymous reviewers and the area chairs for their constructive feedback and thoughtful suggestions, which helped~improve~the~paper.

\bibliography{iclr2027_conference}
\bibliographystyle{iclr2027_conference}
\appendix
\section{Related Work}
\label{sec:related-work}
\paragraph{Classical heavy-tailed MAB.}
Finite-time regret under only a bounded $(1+\alpha)$-moment was
systematically studied by \citet{bubeck2013}.  Using truncated means,
median-of-means, and Catoni estimators, they obtained the gap-independent
rate
$\widetilde O\!\left(
  K^{\frac{\alpha}{1+\alpha}}T^{\frac{1}{1+\alpha}}
  \right)$
and a matching polynomial lower bound, up to logarithmic factors.
Robust MOSS subsequently removed the additional worst-case logarithmic
loss and attained the minimax rate \citep{wei2021}.  Later work developed
estimators that do not require the numerical moment bound
\citep{lee2020}, first-order asymptotically optimal KL-based indices
\citep{agrawal2021}, and algorithms adaptive to unknown tail parameters,
together with limitations on assumption-free adaptation
\citep{genalti2024}.  These results form the classical benchmark for our
quantum MAB guarantees.

\paragraph{Classical heavy-tailed linear bandits.}
\citet{medina2016} initiated the study of heavy-tailed linear bandits
using truncation and median-of-means.  \citet{shao2018} subsequently
introduced MENU under a central-moment condition and TOFU under a
raw-moment condition, obtaining
$\widetilde O\!\left(dT^{\frac{1}{1+\alpha}}\right)$
regret for general action sets.  Their frequently quoted
$\Omega\!\left(dT^{\frac{1}{1+\alpha}}\right)$ lower bound, however,
uses a moment budget of order $d$; normalizing the budget to be
dimension-independent yields only
$\Omega\!\left(
  d^{\frac{\alpha}{1+\alpha}}T^{\frac{1}{1+\alpha}}
  \right)$.
For finite-action contextual linear bandits, \citet{xue2020} obtained
$\widetilde O\!\left(
  \sqrt d\,T^{\frac{1}{1+\alpha}}
  \right)$ regret.  Under a dimension-independent central-moment bound,
\citet{tajdini2025} recently improved the general-action upper and lower
bounds to
$\widetilde O\!\left(
  d^{\frac{1+3\alpha}{2(1+\alpha)}}T^{\frac{1}{1+\alpha}}
  \right)$
and
$\Omega\!\left(
  d^{\frac{2\alpha}{1+\alpha}}T^{\frac{1}{1+\alpha}}
  \right)$,
respectively, and established refined $\log n$-dependent guarantees for
finite action sets.  Our raw-moment assumption implies a central-moment
bound via
$\E|Y-\E Y|^{1+\alpha}\le 2^{1+\alpha}\E|Y|^{1+\alpha}$,
but the converse need not hold.

\paragraph{Quantum bandits.}
Quantum amplitude estimation and quantum Monte Carlo provide the
mean-estimation primitives underlying quantum bandit algorithms
\citep{brassard2002,montanaro2015,hamoudi2021}.  Early quantum bandit
work focused on best-arm identification under coherent superposition
access to action labels \citep{casale2020,wang2021quantum}, a stronger
oracle than the arm-wise access considered here.  \citet{wan2023}
introduced the cumulative-regret model adopted in this paper: the action
is selected classically, and each use of $\mathcal O_a$ or
$\mathcal O_a^\dagger$ is charged as one round.  For bounded rewards,
they obtained $O(K\log T)$ regret for MAB and
$O(d^2\operatorname{polylog}T)$ regret for general-action linear
bandits.  \citet{hikima2024} extended this framework to kernelized
bandits, while \citet{liu2026qlb} derived bounded-reward regret lower
bounds and sharper finite-action linear-bandit algorithms.
{Specializing the analysis of \citet{hikima2024} to linear kernels
gives $O(d^{3/2}\polylog T)$ regret for general action sets
\citep[Appendix~C]{liu2026qlb}, and the design-based elimination
algorithm of \citet{liu2026qlb}, which combines a small-support
$G$-optimal design with a low-bias low-variance quantum estimator and a
design-matched query allocation, attains $\widetilde O(d\log T\log(nT))$
for finite action sets with $n$ actions; Algorithm~\ref{alg:finite-qlb}
recovers this rate at $\alpha=1$ and extends the approach to
$(1+\alpha)$-moments, which \citet{liu2026qlb} leave open even for
bounded variance.  Concurrent work \citep{liu2026regret} proves a matching
$\Omega(d^{3/2}\log(1+T/d^{3/2}))$ lower bound for general action sets and
improves the finite-action upper bound to
$O(d\log T\sqrt{\log(dT)}\min\{\sqrt{\log(nT)},\sqrt d\})$ for bounded
rewards.}
Most closely related to our work, \citet{wu2023quantum} developed
raw-moment quantum mean estimation and obtained
$\widetilde O\!\left(KT^{\frac{1-\alpha}{1+\alpha}}\right)$
MAB regret for every $\alpha\in(0,1]$ and
$\widetilde O\!\left(d^2T^{\frac{1-\alpha}{1+\alpha}}\right)$
linear-bandit regret for $\alpha\in[1/3,1]$.
\citet{luo2026quantum} developed complementary high-probability and
unbiased estimators under central-moment assumptions.  We inherit the
raw-moment estimator from \citet{wu2023quantum}; our contributions lie
in the bandit-level allocation and elimination analyses, improved
regret guarantees, and stopped-query lower bounds.

\section{Omitted Algorithm and Proofs for Quantum Heavy-tailed MAB under Bounded Raw Moments}\label{app:MABproof}
\subsection{Minimax lower bound}

\subsubsection{Rare-event quantum testing}\label{sec:testing}

We prove the lower bound under the raw-moment assumption.  Fix
$p\in(0,p_0]$ and set
\begin{equation}\label{eq:B-def}
  B=(u/(2p))^{1/(1+\alpha)}.
\end{equation}
Define
\begin{equation}\label{eq:two-distributions}
  P_-=(1-p/2)\delta_0+(p/2)\delta_B,\qquad
  P_+=(1-p)\delta_0+p\delta_B.
\end{equation}
Both distributions have raw $(1+\alpha)$-moment at most $u$, since
$rB^{1+\alpha}\le u/2$ for $r\in\{p/2,p\}$.
Their means are $pB/2$ and $pB$, so the mean gap is
\begin{equation}\label{eq:gap-p}
  \Delta=\frac{pB}{2}=\Theta\!\left(u^{1/(1+\alpha)}p^{\alpha/(1+\alpha)}\right).
\end{equation}

\begin{lemma}[Stopped-query hybrid bound]\label{lem:stopped-hybrid}
  For a linear operator $A$ on a Hilbert space $\mathsf H$, write
  \[
    \|A\|_{\rm op}
    :=\sup_{|\phi\rangle\in\mathsf H:\,\|\,|\phi\rangle\|_2=1}
    \|A|\phi\rangle\|_2,
  \]
  the operator (or spectral) norm, equivalently the largest singular value of
  $A$.  Let $O_0$ and  $O_1$ be two unitary candidate oracles acting on the same
  query register, and put
  \[
    D:=\|O_1-O_0\|_{\rm op}
    =\sup_{\|\,|\phi\rangle\|_2=1}
    \|(O_1-O_0)|\phi\rangle\|_2,
  \]
  so $D$ is the largest Euclidean change that one oracle call can produce on a
  common normalized input state.  An unknown hypothesis $J\in\{0,1\}$ is fixed,
  and the test is given black-box access only to $O_J$ and $O_J^\dagger$ (tensored
  with the identity on its private workspace).  Thus $J$ is not revealed to the
  test: it indexes which of the two oracle instances is present and does not
  denote a bandit action.  The test may use intermediate measurements and a
  data-dependent stopping rule.  Let $N$ be its number of oracle calls and
  $\widehat J$ its output, and write $\Pr_j$ and $\E_j$ when $J=j$.  Suppose
  \[
    \Pr_j(\widehat J\ne j)\le\frac1{16},\qquad j\in\{0,1\},
    \qquad Q:=\E_0N.
  \]
  There are universal constants $c,D_0>0$ such that, whenever $D\le D_0$,
  \begin{equation}\label{eq:stopped-hybrid}
    Q\ge \frac{c}{D}.
  \end{equation}
\end{lemma}

\begin{proof}
  Set $m=\lceil8Q\rceil$ and form a fixed-budget test by interrupting the
  original test immediately after its $m$th query.  On timeout, output
  ``alternative.''  Under $O_0$, Markov's inequality gives
  $\Pr_0(N>m)\le Q/m\le1/8$, so the new null error is at most
  $1/16+1/8=3/16$.  Under $O_1$, the forced timeout answer is correct, so the
  alternative error remains at most $1/16$.  Hence the probability of outputting
  ``alternative'' differs by at least $3/4$ between the two oracles.

  Purify all intermediate measurements and classically controlled operations.
  Pad branches that stop early by oracle-independent identity operations.  The
  result is an $m$-query unitary computation followed by one measurement.  At
  each query slot, the history register controls a direct sum of $I$, $O_j$, and
  $O_j^\dagger$; consequently the operator-norm difference between the slot under
  $J=1$ and the same slot under $J=0$ is at most
  $\max\{\|O_1-O_0\|_{\rm op},\|O_1^\dagger-O_0^\dagger\|_{\rm op}\}$.
  Let
  $|\Phi_t^{(j)}\rangle$ be its state just after the $t$th query when the oracle
  is $O_j$.  A telescoping hybrid argument and unitary invariance give
  \[
    \bigl\|\,|\Phi_m^{(1)}\rangle-|\Phi_m^{(0)}\rangle\,\bigr\|_2
    \le \sum_{t=1}^m
    \max\{\|O_1-O_0\|_{\rm op},
    \|O_1^\dagger-O_0^\dagger\|_{\rm op}\}
    =mD.
  \]
  The two operator norms are equal.  The variation distance between the outcomes
  of any final measurement is at most the trace distance of the final states,
  which is at most a universal constant times $mD$.  The preceding $3/4$
  separation therefore implies $mD\ge c_0$.  Since
  $m\le8Q+1$, taking $D_0$ small enough yields \eqref{eq:stopped-hybrid}.
\end{proof}

\begin{theorem}[Constant-confidence quantum mean testing]\label{thm:mean-lower}
  There are constants $c,c_0>0$ such that, for every $\alpha\in(0,1]$, $u>0$,
  and sufficiently small $\Delta>0$, any quantum algorithm that distinguishes
  $P_-$ from $P_+$ with error at most $c_0$ satisfies
  \begin{equation}\label{eq:mean-lower}
    \E_{P_-}N\ge
    c\,u^{1/(2\alpha)}\Delta^{-\frac{1+\alpha}{2\alpha}}.
  \end{equation}
\end{theorem}

\begin{proof}
  Choose the normalized auxiliary state to be fixed and extend the state
  preparation in \eqref{eq:oracle} to the canonical planar rotation
  \[
    O_r=
    \begin{pmatrix}
      \sqrt{1-r} & -\sqrt r   \\
      \sqrt r    & \sqrt{1-r}
    \end{pmatrix}
  \]
  for $r\in[0,1]$, on the span of the reward basis states $|0\rangle$ and
  $|B\rangle$.  Here $r$ is the probability of the rare reward $B$, so the two
  hypothesis oracles are $O_-:=O_{p/2}$ and $O_+:=O_p$.  Their rotation angles
  are $\vartheta_- = \arcsin\sqrt{p/2}$ and
  $\vartheta_+=\arcsin\sqrt p$, hence
  \[
    \|O_+-O_-\|_{\rm op}
    =2\sin\!\left(\frac{|\vartheta_+-\vartheta_-|}{2}\right)
    =\Theta(\sqrt p).
  \]
  Applying Lemma \ref{lem:stopped-hybrid} gives
  $\E_{P_-}N=\Omega(p^{-1/2})$.  Solving \eqref{eq:gap-p} for $p$ gives
  \[
    p=\Theta\!\left(\Delta^{(1+\alpha)/\alpha}u^{-1/\alpha}\right),
  \]
  which proves \eqref{eq:mean-lower}.
\end{proof}

\subsubsection{Bandit reduction}

Use one reference arm with deterministic reward $3pB/4$ and $K-1$ candidate arms.  In the null instance, every candidate has distribution $P_-$; in alternative $i$, candidate $i$ has distribution $P_+$ and the other candidates remain $P_-$.  The reference is optimal under the null, candidate $i$ is optimal under alternative $i$, and every relevant gap equals
\begin{equation}\label{eq:g-def}
  g=\frac{pB}{4}=\Theta\!\left(u^{1/(1+\alpha)}p^{\alpha/(1+\alpha)}\right).
\end{equation}
The deterministic arm respects the moment constraint when $p$ is below a universal constant.

\begin{lemma}[One-sided bandit-to-testing reduction]\label{lem:bandit-test}
  Let a policy have worst-case expected regret at most $M$ on the preceding hard family.  If $M\le cTg$, then for every candidate $i$ its expected number of null-instance queries satisfies
  \[
    \E_0N_i(T)=\Omega\!\left(u^{1/(2\alpha)}g^{-\frac{1+\alpha}{2\alpha}}\right).
  \]
  Consequently,
  \begin{equation}\label{eq:two-branch}
    M=\Omega\!\left(\min\left\{Tg,\;K u^{1/(2\alpha)}g^{1-\frac{1+\alpha}{2\alpha}}\right\}\right).
  \end{equation}
\end{lemma}

\begin{proof}
  Let $N_i(T)$ count rounds in which the policy selects candidate action $i$.
  Run the policy as a tester and output ``alternative $i$'' when
  $N_i(T)>T/2$.  Under the null, action $i$ has gap $g$, and hence
  \[
    \Pp_0(N_i(T)>T/2)\le \frac{2M}{Tg}.
  \]
  Under alternative $i$, every other action has gap at least $g$.  Therefore
  \[
    \Pp_i(N_i(T)\le T/2)\le \frac{2M}{Tg}.
  \]
  All oracles except that of action $i$ are fixed and can be simulated without
  querying the unknown oracle.  When the policy queries action $i$, the tester
  uses its unknown oracle; a round in which the policy makes no oracle call costs
  the tester nothing.  Thus the test's null expected query count is at most
  $\E_0N_i(T)$.  If $M\le cTg$, both testing errors are at most $1/16$, and
  \Cref{thm:mean-lower} yields the displayed lower bound on $\E_0N_i(T)$.
  Summing over the $K-1$ candidates and multiplying by their null gap $g$ gives
  the second branch of \eqref{eq:two-branch}.  If $M>cTg$, the first branch
  already holds.
\end{proof}

Balancing the two branches in \eqref{eq:two-branch} means $T\asymp K u^{1/(2\alpha)}g^{-\frac{1+\alpha}{2\alpha}}$, or
\begin{equation}\label{eq:g-opt}
  g\asymp u^{1/(1+\alpha)}(K/T)^{\frac{2\alpha}{1+\alpha}}.
\end{equation}
This yields the polynomial lower bound.  A second lower bound follows because
bounded Bernoulli rewards are contained in the raw-moment class after constant
rescaling: the point-versus-interval lower-bound construction of
\cite{liu2026qlb} gives $\Omega(K\log(T/K))$.  Taking the larger of the two
bounds is, up to a factor two, their sum.

\begin{restatedtheorem}{thm:mab-lower}{QMAB minimax lower bounds, restated}
  There exist universal constants $c,C>0$ such that, for every
  $\alpha\in(0,1]$, $u>0$, $K\ge2$, and $T\ge CK$,
  \begin{align}
     & \inf_{\mathsf{Alg}}
    \sup_{\boldsymbol{\nu}\in
      (\cH_{\alpha}^{\rm raw}(u))^K}
    \Reg_T(\mathsf{Alg},\boldsymbol{\nu})
     & \ge
    c\Bigg[
       T\min\!\left\{
       1,\,
       u^{\frac{1}{1+\alpha}}
       \left(\frac{K}{T}\right)^{\frac{2\alpha}{1+\alpha}}
       \right\}
       +
       \min\!\left\{1,u^{\frac{1}{1+\alpha}}\right\}
       K\log\frac{T}{K}
       \Bigg].
    \label{eq:mab-minimax-lower-restated}
  \end{align}
  Here the supremum ranges over valid arm-wise quantum reward-oracle
  instances whose reward distributions belong to
  $\cH_{\alpha}^{\rm raw}(u)$.

  Consequently, in the non-saturated regime, the polynomial
  heavy-tail term is
  $
    \Omega\!\left(
    u^{\frac{1}{1+\alpha}}
    K^{\frac{2\alpha}{1+\alpha}}
    T^{\frac{1-\alpha}{1+\alpha}}
    \right).
  $
  If $u$ is bounded below by a positive universal constant, the second
  term in \eqref{eq:mab-minimax-lower-restated} simplifies to
  $\Omega(K\log(T/K))$.
\end{restatedtheorem}

\begin{proof}
  Substitute \eqref{eq:g-opt} into
  \eqref{eq:two-branch} when the resulting gap is below the universal constant
  allowed by the construction.  Otherwise choose a fixed sufficiently small
  gap; the first branch gives $\Omega(T)$.  The bounded-reward construction
  supplies the logarithmic term, and the maximum of the two valid lower bounds
  dominates half their sum.
\end{proof}

\subsection{QMAB Upper-Bound Details}
\label{app:qmab-upper}


The raw-moment algorithm uses the estimator of  \cite{wu2023quantum}.

\begin{lemma}[Raw-moment QTME \cite{wu2023quantum}]\label{lem:qtme}
  If $\E|Y|^{1+\alpha}\le u$, then for every accuracy
  $\rho\in(0,1]$ and failure probability $\delta\in(0,1/3)$, the QTME of
  \cite{wu2023quantum} returns $\widehat\mu$ such that
  \[
    \Pr(|\widehat\mu-\mu|>\rho)\le\delta
  \]
  using at most
  \begin{equation}\label{eq:qtme-cost}
    O_\alpha\!\left(
    u^{\frac1{2\alpha}}\rho^{-\frac{1+\alpha}{2\alpha}}
    \left(\log\frac1\delta\right)^{5/2}
    \right)
  \end{equation}
  oracle queries, up to rounding and lower-order logarithms.  In particular, the
  confidence dependence is not suppressed in \eqref{eq:qtme-cost}.
\end{lemma}

\begin{proof}[Source and parameter conversion]
  \cite{wu2023quantum}'s Theorem~3 uses a tuning parameter $N$, makes
  $O(N\log^{3/2}(1/\delta))$ queries, and gives error
  \[
    O_\alpha\!\left(
    u^{\frac1{1+\alpha}}
    \frac{(\log(1/\delta))^{\frac{2\alpha}{1+\alpha}}}
    {N^{\frac{2\alpha}{1+\alpha}}}
    \right).
  \]
  Solving this expression for $N$ at target error $\rho$ contributes one further
  factor $\log(1/\delta)$; multiplying by the
  $\log^{3/2}(1/\delta)$ implementation cost gives \eqref{eq:qtme-cost}.
  No new mean-estimation result is claimed here.
\end{proof}

For later use, let $Q_{\rm raw}(\rho,\delta;u)$ be a deterministic upper
bound from \Cref{lem:qtme}.  The following phased policy differs from the
batch-UCB algorithm of \cite{wu2023quantum}: every surviving action is estimated at the
same accuracy in a phase, and actions are eliminated before the next phase.

\begin{restatedtheorem}{thm:mab-upper}{Heavy-tail quantum arm elimination, restated}
  For every $T\ge K$, Algorithm~\ref{alg:qmab-elimination} with
  $\delta=T^{-2}$ satisfies, under the raw-moment condition,
  \[
    \Reg_T=\wtO\!\left(
    u^{1/(1+\alpha)}K^{\frac{2\alpha}{1+\alpha}}T^{\frac{1-\alpha}{1+\alpha}}
    +K\log T\right).
  \]
\end{restatedtheorem}

\begin{proof}
  Let $\mathcal E$ be the event that every completed estimate satisfies
  $|\widehat\mu_\ell(a)-\mu(a)|\le\eps_\ell$.  Conditional on the history before
  phase $\ell$, its active set is fixed.  Hence
  \[
    \Pr(\mathcal E^c)
    \le\sum_{\ell\ge1}|\cV_\ell|\delta_\ell
    \le\frac\delta2\sum_{\ell\ge1}(\ell+1)^{-2}<\delta.
  \]
  Fix $a^\star\in\arg\max_a\mu(a)$.  On $\mathcal E$, induction shows that
  $a^\star$ is never eliminated: for every active $a$,
  \[
    \widehat\mu_\ell(a^\star)
    \ge\mu^\star-\eps_\ell
    \ge\mu(a)-\eps_\ell
    \ge\widehat\mu_\ell(a)-2\eps_\ell.
  \]
  If $a\in\cV_{\ell+1}$, then
  \[
    \mu(a)\ge\widehat\mu_\ell(a)-\eps_\ell
    \ge\widehat\mu_\ell(a^\star)-3\eps_\ell
    \ge\mu^\star-4\eps_\ell.
  \]
  Thus every query in phase $\ell\ge2$ incurs regret at most
  $4\eps_{\ell-1}=8\eps_\ell$; the same bound holds in the first phase after
  enlarging the constant because means lie in $[-1,1]$.

  Let $L$ be the last completed phase.  Suppressing only polylogarithmic factors
  in $T,K,u$, \Cref{lem:qtme} gives
  \[
    q_\ell=\widetilde O\!\left(
    u^{\frac1{2\alpha}}
    \eps_\ell^{-\frac{1+\alpha}{2\alpha}}+1\right),
  \]
  that is, $q_\ell\le\widetilde C\,(u^{1/(2\alpha)}\eps_\ell^{-(1+\alpha)/(2\alpha)}+1)$
  with $\widetilde C$ polylogarithmic in $T,K,u$.  Since the cap $q_\ell$ is
  taken equal to the bound \eqref{eq:qtme-cost} up to rounding, also
  $q_\ell\ge c\,u^{1/(2\alpha)}\eps_\ell^{-(1+\alpha)/(2\alpha)}$ for a
  constant $c>0$.

  \emph{Exploration.}  For an action $a$, let $L_a\le L$ be the number of
  completed phases in which $a$ was active and let
  $N_a=\sum_{\ell\le L_a}q_\ell$ be the number of queries it received in those
  phases, so that $\sum_{a\in[K]}N_a\le T$.  Every query in phase $\ell$
  incurs regret at most $8\eps_\ell$, hence the exploration regret on
  $\mathcal E$ is
  \begin{align*}
    \sum_{\ell=1}^L8\eps_\ell|\cV_\ell|q_\ell
    &=\sum_{a\in[K]}\sum_{\ell\le L_a}8\eps_\ell q_\ell
    \le\sum_{a\in[K]}\Bigl(
      8\widetilde C\,u^{\frac1{2\alpha}}
      \sum_{\ell\le L_a}2^{\ell\frac{1-\alpha}{2\alpha}}
      +8\widetilde C\sum_{\ell\ge1}2^{-\ell}\Bigr)\\
    &\le\sum_{a\in[K]}\Bigl(
      C_\alpha\widetilde C\,u^{\frac1{2\alpha}}
      \eps_{L_a}^{-\frac{1-\alpha}{2\alpha}}+8\widetilde C\Bigr),
  \end{align*}
  because $\eps_\ell^{\,1-\frac{1+\alpha}{2\alpha}}=2^{\ell(1-\alpha)/(2\alpha)}$
  grows geometrically in $\ell$ when $\alpha<1$, so the sum is at most
  $C_\alpha$ times its last term (at $\alpha=1$ every term equals one and the
  sum is $L_a=O(\log T)$, which is absorbed by the $\widetilde O$ in the
  first term).  The lower
  bound on $q_\ell$ converts accuracy into budget:
  $\eps_{L_a}^{-(1+\alpha)/(2\alpha)}\le q_{L_a}/(c\,u^{1/(2\alpha)})
  \le N_a/(c\,u^{1/(2\alpha)})$, hence
  \[
    u^{\frac1{2\alpha}}\eps_{L_a}^{-\frac{1-\alpha}{2\alpha}}
    =u^{\frac1{2\alpha}}
      \Bigl(\eps_{L_a}^{-\frac{1+\alpha}{2\alpha}}\Bigr)^{\frac{1-\alpha}{1+\alpha}}
    \le c^{-\frac{1-\alpha}{1+\alpha}}\,
      u^{\frac1{2\alpha}-\frac{1-\alpha}{2\alpha(1+\alpha)}}
      N_a^{\frac{1-\alpha}{1+\alpha}}
    =c^{-\frac{1-\alpha}{1+\alpha}}\,
      u^{\frac1{1+\alpha}}N_a^{\frac{1-\alpha}{1+\alpha}}.
  \]
  Since $x\mapsto x^{(1-\alpha)/(1+\alpha)}$ is concave and
  $\sum_aN_a\le T$, Jensen's inequality gives
  \[
    \sum_{a\in[K]}N_a^{\frac{1-\alpha}{1+\alpha}}
    \le K\Bigl(\frac TK\Bigr)^{\frac{1-\alpha}{1+\alpha}}
    =K^{\frac{2\alpha}{1+\alpha}}T^{\frac{1-\alpha}{1+\alpha}},
  \]
  so the exploration regret on $\mathcal E$ is
  $\widetilde O(u^{1/(1+\alpha)}K^{2\alpha/(1+\alpha)}T^{(1-\alpha)/(1+\alpha)}
  +K\log T)$.  This is the shared-budget step of
  Remark~\ref{rem:qmab-improvement}: it uses only the per-action budgets and
  their sum, not the elimination structure.

  \emph{Exploitation.}  The action played after phase $L$ has gap at most
  $4\eps_L$, so the exploitation regret is at most $4T\eps_L$.  Phase $L+1$
  did not fit into the budget, so, by the geometric growth of $q_\ell$,
  \[
    T<\sum_{\ell=1}^{L+1}|\cV_\ell|q_\ell
    \le\sum_{\ell=1}^{L+1}Kq_\ell
    \le C_\alpha\widetilde C\,K\Bigl(
      u^{\frac1{2\alpha}}\eps_{L+1}^{-\frac{1+\alpha}{2\alpha}}+L+1\Bigr).
  \]
  If $T\ge2C_\alpha\widetilde CK(L+1)$, the rounding term is at most $T/2$,
  and solving for $\eps_{L+1}=\eps_L/2$ gives
  \[
    \eps_L\le C\,u^{\frac1{1+\alpha}}\Bigl(\frac KT\Bigr)^{\frac{2\alpha}{1+\alpha}},
    \qquad\text{hence}\qquad
    4T\eps_L\le4C\,u^{\frac1{1+\alpha}}K^{\frac{2\alpha}{1+\alpha}}
      T^{\frac{1-\alpha}{1+\alpha}},
  \]
  with $C$ polylogarithmic in $T,K,u$.  Otherwise $T=\widetilde O(K\log T)$
  and $\Reg_T\le2T$ is of the order of the additive term.  The same display
  covers the case $L=0$ in which no phase fits: then
  $T<Kq_1=\widetilde O(K(u^{1/(2\alpha)}+1))$.  If $u\le1$ this gives
  $T=\widetilde O(K)$, covered by the additive term; otherwise
  $T^{2\alpha/(1+\alpha)}=\widetilde O(u^{1/(1+\alpha)}K^{2\alpha/(1+\alpha)})$
  and $\Reg_T\le2T$ is at most a polylogarithmic factor times the first term
  of the theorem.
  The $+1$ rounding in every arm--phase pair gives $K\log T$.  Finally,
  $\Reg_T\le2T$ deterministically, so the failure event contributes at most
  $2T\delta=2/T$.
\end{proof}

\section{Omitted Algorithm and Proofs for Quantum Heavy-tailed Linear Bandits under Bounded Raw Moments}\label{app:LinearProof}
\subsection{Lower-bound proofs}\label{app:qlb-lower}

\subsubsection{Finite-action embedding}

The multi-armed hard family embeds in a linear model without using $K\gg d$.  Let
\begin{equation}\label{eq:actions}
  a_1=e_1,\qquad a_i=\frac23e_1+\frac{\sqrt5}{3}e_i,\quad i=2,\ldots,d.
\end{equation}
Every action has unit norm.  Set
\begin{equation}\label{eq:theta-family}
  \theta^{(0)}=\frac{3pB}{4}e_1,\qquad
  \theta^{(i)}=\theta^{(0)}+\frac{3pB}{2\sqrt5}e_i.
\end{equation}
Under $\theta^{(0)}$, action $a_1$ has mean $3pB/4$ and every $a_i$,
$i\ge2$, has mean $pB/2$.  Under $\theta^{(i)}$, the mean of $a_i$ becomes
$pB$, while all other means are unchanged.  Assign the deterministic reference
distribution to $a_1$, $P_-$ to a baseline candidate, and $P_+$ to the
elevated candidate.  This is a valid linear-mean reward family; for small
$pB$, all parameters have norm at most one.

\begin{restatedtheorem}{thm:qlb-lower}{Finite-action QLB lower bound, restated}
  For every $d\ge2$ and $T\ge Cd$, there exists a fixed action set
  $\cA\subset\R^d$ with $|\cA|=d$ such that every quantum linear-bandit policy
  has raw-moment regret
  \[
    \Reg_T=\Omega\!\left(
    T\min\!\left\{1,
    u^{\frac1{1+\alpha}}
    \left(\frac dT\right)^{\frac{2\alpha}{1+\alpha}}\right\}\right).
  \]
  For normalized $u=\Theta(1)$, the bound also contains the additive term
  $\Omega(d\log(T/d))$.
\end{restatedtheorem}

\begin{proof}
  The mean vectors induced by \eqref{eq:theta-family} reproduce the multi-armed
  hard family exactly, so \Cref{lem:bandit-test} applies with $K=d$.  Optimizing
  $g$, or fixing it at a sufficiently small universal constant when the optimum
  would be larger, gives the displayed raw-moment term.  The bounded-reward
  $\Omega(d\log(T/d))$ construction embeds through the same action set as in
  \cite{liu2026qlb}.  The maximum of the polynomial and logarithmic lower bounds
  dominates half their sum.
\end{proof}

The finite embedding is enough for minimax lower bounds over the class of arbitrary action sets.  The next result shows that finiteness itself is not the source of hardness.  Radially extend the actions in \eqref{eq:actions} and set

\subsubsection{Compact infinite action set}

\begin{equation}\label{eq:ray-actions}
  \cA_{\rm ray}:=\bigcup_{i=1}^d\{t a_i:t\in[0,1]\}.
\end{equation}
This is a compact, infinite, continuously parameterized action set.  For a
candidate ray, define the reward at $t a_i$ to be $B$ with probability $tr_i$
and zero otherwise, where $r_i\in\{p/2,p\}$ is the rare-event probability at
$a_i$; on the reference ray use the deterministic reward $3tpB/4$.  These
distributions have the required linear means and satisfy the raw-moment bound.

\begin{theorem}[Continuous-action QLB lower bound]\label{thm:ray-lower}
  For every $d\ge2$ and $T\ge Cd$, there is a compact infinite action set $\cA_{\rm ray}\subset\R^d$ for which every quantum linear-bandit policy suffers
  \begin{equation}\label{eq:ray-lower}
    \Reg_T=\Omega\!\left(
    T\min\!\left\{1,
    u^{\frac1{1+\alpha}}
    \left(\frac dT\right)^{\frac{2\alpha}{1+\alpha}}\right\}
    \right)
  \end{equation}
  under the raw-moment assumption.  In the normalized regime one may add
  $\Omega(d\log(T/d))$.
\end{theorem}

\begin{proof}
  Under the null instance, every nonzero point on candidate ray $i$ has gap at least
  $3pB/4-tpB/2\ge pB/4=g$.  Under alternative $i$, every action outside ray $i$ has gap at least $g$.  Therefore the testing reduction in \Cref{lem:bandit-test} remains valid when $N_i(T)$ counts all queries to the $i$th ray.
  The common origin is assigned to no candidate ray; it is deterministic, uninformative, and has gap at least $g$ on every hard instance.

  It remains to check that choosing $t<1$ cannot make testing easier.  In the canonical two-dimensional reward-oracle representation, the two candidate oracles at scale $t$ differ by the angle
  \[
    \left|\arcsin\sqrt{tp}-\arcsin\sqrt{tp/2}\right|
    \le C\sqrt t\,\sqrt p\le C\sqrt p.
  \]
  Thus every variable-$t$ query has operator separation at most a query at the
  endpoint $a_i$.  For a tester whose query may choose a different $t$ in every
  round, the hybrid sum is bounded by $C\sqrt p$ times the total number of
  queries to the ray.  Applying \Cref{lem:stopped-hybrid} lower bounds the null
  expected number of such queries by $\Omega(p^{-1/2})$.  The reduction in
  \Cref{lem:bandit-test}, with $N_i(T)$ counting all selections on the $i$th ray,
  then applies unchanged.  Summing over rays and optimizing $g$ (with the same
  constant-gap saturation as in \Cref{thm:mab-lower}) proves the
  raw-moment term.  Applying
  the same radial thinning to the bounded-reward point-versus-interval
  construction in \cite{liu2026qlb} gives the additive logarithmic term.
\end{proof}

\begin{remark}[What the continuous lower bound does not prove]
  The set \eqref{eq:ray-actions} has only $d$ informative directions.  It proves a genuine infinite-action lower bound, but it is not a lower bound for a rich convex body containing many mixed directions.  {Remark~\ref{rem:qlb-gaps} in the main text states the resulting dimension gaps, and Proposition~\ref{prop:hypercube} in Appendix~\ref{app:hypercube} shows that mixed directions do not help the hybrid argument: a hypercube instance in which every action is informative about all coordinates yields the same rate as the $d$-armed embedding.}
\end{remark}

\subsection{Finite action sets}\label{app:finite-qlb}

The finite-action improvement uses an unbiased raw-moment scalar estimator,
rather than a high-probability estimate for every support action.

\begin{lemma}[Unbiased raw-moment QTME]\label{lem:raw-unbiased}
  Suppose $\E|Y_a|^{1+\alpha}\le u$.  For every target
  $\rho\in(0,u^{1/(1+\alpha)}]$, there is a quantum procedure returning an
  estimate satisfying
  \begin{equation}\label{eq:raw-unbiased-moment}
    \E\widehat\mu(a)=\mu(a),
    \qquad
    \E|\widehat\mu(a)-\mu(a)|^{1+\alpha}\le\rho^{1+\alpha},
  \end{equation}
  using
  \begin{equation}\label{eq:raw-unbiased-cost}
    {\Lambda\cdot O_\alpha\!\left(
    u^{\frac1{2\alpha}}
    \rho^{-\frac{1+\alpha}{2\alpha}}
    \right)}
  \end{equation}
  queries in expectation {, where $\Lambda=\Lambda_\alpha(T)$ is a factor polylogarithmic in $T$. It collects the logarithms hidden in the query bound of \citet[Theorem~3.7]{luo2026quantum}, which arise from the confidence parameter $\delta=\mathrm{poly}(\rho/u^{1/(1+\alpha)})$ of the inner high-probability estimator and are therefore $O(\log(u^{1/(1+\alpha)}/\rho))$; the multilevel construction itself adds only a constant factor. Since $\rho\asymp u^{1/(1+\alpha)}q^{-2\alpha/(1+\alpha)}$ by \eqref{eq:raw-unbiased-budget} and only phases with $\Lambda q\le T$ are run, this is $O(\log T)$ for the accuracies used in Algorithm~\ref{alg:finite-qlb}.  Equivalently, there is a constant
  $C_\alpha>0$ such that, for every nominal budget $q\ge1$, the procedure with
  parameter $q$ makes at most $\Lambda q$ queries in expectation and its
  mean-zero error $e$ satisfies}
  \begin{equation}\label{eq:raw-unbiased-budget}
    \E e=0,
    \qquad
    \E|e|^{1+\alpha}\le{C_\alpha\,u\,q^{-2\alpha}}.
  \end{equation}
 {Here $q$ is a tuning parameter of the estimator that determines its accuracy through \eqref{eq:raw-unbiased-budget}; the expected number of oracle queries is $\Lambda q$, and only the latter is charged to the horizon. This matches the form of \citet[Theorem~3.7]{luo2026quantum}, whose error bound $\E|\widehat\mu-\mu|^{1+\alpha}\le\rho^{1+\alpha}$ carries no logarithmic factor.}
  The procedure is a direct raw-moment corollary of the unbiased estimator of
  \cite{luo2026quantum}; its random query count is part of their MLMC
  construction.  The reduction and estimator internals are given in
  \Cref{app:central-raw-corollary} so that the main development uses only the
  raw-moment interface above.
\end{lemma}

\begin{lemma}[Small-support approximate $G$-design]\label{lem:g-design}
  Let $\cV\subseteq\R^d$ span a $d_\ell$-dimensional subspace.  There are
  $S=\{a_1,\ldots,a_s\}\subseteq\cV$ and $\pi\in\Delta(S)$ such that
  \begin{equation}\label{eq:dimension-design}
    s\le c_0d_\ell,\qquad
    M=\sum_{i=1}^s\pi(a_i)a_i a_i^\top,
    \qquad
    \sup_{a\in\cV}a^\top M^+a\le c_1d_\ell.
  \end{equation}
  For every $a\in\operatorname{span}(\cV)$, define
  \begin{equation}\label{eq:dimension-reconstruction}
    \gamma_i(a)=\pi(a_i)a_i^\top M^+a.
  \end{equation}
  Then
  \begin{equation}\label{eq:design-identities}
    a=\sum_{i=1}^s\gamma_i(a)a_i,
    \qquad
    \sum_{i=1}^s\frac{\gamma_i(a)^2}{\pi(a_i)}
    =a^\top M^+a\le c_1d_\ell.
  \end{equation}
\end{lemma}

\begin{proof}
  Work in an orthonormal coordinate system for
  $\operatorname{span}(\cV)$, whose dimension is $d_\ell$.  The
  Kiefer--Wolfowitz equivalence theorem gives an optimal probability measure
  $\xi$ with information matrix $M_\xi\succ0$ satisfying
  \[
    \sup_{a\in\cV}a^\top M_\xi^{-1}a=d_\ell,
  \]
  and every point receiving positive mass has leverage $d_\ell$
  \cite{kiefer1960}.  By Carath\'eodory's theorem, the same matrix can first be
  represented by at most $d_\ell(d_\ell+1)/2+1$ weighted actions.

  For such a representation, write
  $b_i=\sqrt{\xi_i}\,M_\xi^{-1/2}a_i$.  Then
  $\sum_i b_ib_i^\top=I_{d_\ell}$ and
  $\|b_i\|_2^2=d_\ell\xi_i$ on the support.  Constant-accuracy spectral
  sparsification selects $O(d_\ell)$ of these vectors and coefficients $s_i\ge0$
  so that
  \[
    \tfrac12 I_{d_\ell}\preceq
    \sum_i s_i b_ib_i^\top\preceq2I_{d_\ell}.
  \]
  Define $\widetilde\pi_i=s_i\xi_i$.  Taking traces and using
  $\|b_i\|_2^2=d_\ell\xi_i$ shows
  $\sum_i\widetilde\pi_i\in[1/2,2]$.  After normalizing these weights to sum to
  one, their information matrix $M$ satisfies
  $cM_\xi\preceq M\preceq CM_\xi$ for universal constants.  Consequently
  $\sup_{a\in\cV}a^\top M^+a\le c_1d_\ell$ and the support has size at most
  $c_0d_\ell$.
  This is the standard sparsified-design construction; finite-set
  algorithms and rounding guarantees are given, for example, by
  \cite{allenzhu2021}.

  Returning to the ambient coordinates, $a\in\operatorname{range}(M)$ and hence
  \[
    \sum_i\gamma_i(a)a_i=MM^+a=a.
  \]
  Moreover,
  \[
    \sum_i\frac{\gamma_i(a)^2}{\pi(a_i)}
    =\sum_i\pi(a_i)(a_i^\top M^+a)^2
    =a^\top M^+MM^+a=a^\top M^+a.
  \]
\end{proof}

\paragraph{One constant-success replicate.}
Fix an active set $\cV_\ell$, let
$d_\ell=\dim(\operatorname{span}(\cV_\ell))$, and compute the design in
\Cref{lem:g-design}.  For target accuracy $\eps_\ell$, allocate {nominal
budgets (accuracy parameters in the sense of \Cref{lem:raw-unbiased})}
\begin{align}
  q_{\ell,i}^{\rm raw}
   & =\left\lceil c_\alpha
  u^{\frac1{2\alpha}}
  d_\ell^{\frac{1+\alpha}{4\alpha}}
  \eps_\ell^{-\frac{1+\alpha}{2\alpha}}
  \sqrt{\pi(a_i)}\right\rceil,
  \label{eq:finite-allocation-raw}
\end{align}
{so that support action $a_i$ receives $\Lambda q_{\ell,i}^{\rm raw}$ oracle
queries in expectation, where $\Lambda$ is the overhead of
\Cref{lem:raw-unbiased}.}
Run the support estimators independently.  With
$e_i=\widehat\mu(a_i)-\mu(a_i)$, predict every $a\in\cV_\ell$ by
\begin{equation}\label{eq:finite-prediction}
  \widetilde\mu(a)=\sum_{i=1}^s\gamma_i(a)\widehat\mu(a_i).
\end{equation}

\begin{lemma}[Fixed-action prediction]\label{lem:finite-fixed-action}
  Before timeout, the constant $c_\alpha$ can
  be chosen so that, for every fixed $a\in\cV_\ell$,
  \begin{equation}\label{eq:finite-fixed-action}
    \E|\widetilde\mu(a)-\mu(a)|^{1+\alpha}
    \le \frac{\eps_\ell^{1+\alpha}}{48}.
  \end{equation}
  One replicate has expected query cost at most
  \begin{align}
    U_\ell^{\rm raw}
     & {{}=\Lambda\sum_{i=1}^s q_{\ell,i}^{\rm raw}
    \le\Lambda\cdot O_\alpha\!\left(
    u^{\frac1{2\alpha}}
    d_\ell^{\frac{1+3\alpha}{4\alpha}}
    \eps_\ell^{-\frac{1+\alpha}{2\alpha}}+d_\ell\right)}
    =\widetilde O_\alpha\!\left(
    u^{\frac1{2\alpha}}
    d_\ell^{\frac{1+3\alpha}{4\alpha}}
    \eps_\ell^{-\frac{1+\alpha}{2\alpha}}+d_\ell\right),
    \label{eq:finite-replicate-raw}
  \end{align}
  {where the nominal budgets enter \eqref{eq:finite-fixed-action} and the
  overhead $\Lambda$ enters only the query count.}
\end{lemma}

\begin{proof}
  The support errors are independent and mean zero, so the von Bahr--Esseen
  inequality \cite{vonbahr1965} and \eqref{eq:raw-unbiased-budget} give
  \[
    \E\left|\sum_i\gamma_i(a)e_i\right|^{1+\alpha}
    \le C_\alpha u\sum_i|\gamma_i(a)|^{1+\alpha}
    (q_{\ell,i}^{\rm raw})^{-2\alpha}.
  \]
  Substituting \eqref{eq:finite-allocation-raw} and
  $\gamma_i(a)=\pi(a_i)a_i^\top M^+a$ yields
  \begin{align*}
    \E|\widetilde\mu(a)-\mu(a)|^{1+\alpha}
     & \le C_\alpha c_\alpha^{-2\alpha}\eps_\ell^{1+\alpha}
    d_\ell^{-\frac{1+\alpha}{2}}
    \sum_i\pi(a_i)|a_i^\top M^+a|^{1+\alpha}                          \\
     & \le C_\alpha c_\alpha^{-2\alpha}\eps_\ell^{1+\alpha}
    d_\ell^{-\frac{1+\alpha}{2}}
    \left(\sum_i\pi(a_i)|a_i^\top M^+a|^2\right)^{\frac{1+\alpha}{2}} \\
     & \le C_\alpha c_\alpha^{-2\alpha}c_1^{\frac{1+\alpha}{2}}
    \eps_\ell^{1+\alpha}.
  \end{align*}
  The second line uses monotonicity of $L_p$ norms under the probability weights
  $\pi$, since $1+\alpha\le2$.  Taking $c_\alpha$ sufficiently large proves
  \eqref{eq:finite-fixed-action}.  Finally,
  $\sum_i\sqrt{\pi(a_i)}\le\sqrt{s}\le\sqrt{c_0d_\ell}$ gives
  \eqref{eq:finite-replicate-raw}{, after multiplying the sum of the
  nominal budgets by the per-call overhead $\Lambda$ of
  \Cref{lem:raw-unbiased}; the moment bound \eqref{eq:finite-fixed-action}
  uses the constant $C_\alpha$ of \eqref{eq:raw-unbiased-budget} and does
  not involve $\Lambda$}.
\end{proof}

\paragraph{Timeout and simultaneous accuracy.}
The unbiased raw-moment estimator has only an expected query guarantee.  In
each replicate, interrupt all remaining calls once the total query count
reaches $6U_\ell^{\rm raw}$ {(computed with the overhead $\Lambda$
included, so that $U_\ell^{\rm raw}$ bounds the expected number of queries
of the replicate)} and mark that replicate as failed.
Set all predictions from a timed-out replicate to zero, so the subsequent
median is always well defined.
Markov's inequality bounds the timeout probability by $1/6$.  On an
uninterrupted replicate, \eqref{eq:finite-fixed-action} and Markov's inequality
give a fixed-action error probability at most $1/6$ after adjusting constants.
Thus every fixed-action prediction is accurate to $\eps_\ell$ with probability
at least $2/3$, including timeout.

For each fixed action, a Chernoff bound makes its median fail with probability
at most $\delta/[2n(\ell+1)^2]$.  A union bound over actions and phases gives
\begin{equation}\label{eq:finite-simultaneous}
  \Pr\!\left(
  |\widehat\mu_\ell(a)-\mu(a)|\le\eps_\ell
  \text{ for every completed phase and active }a
  \right)\ge1-\delta.
\end{equation}

\begin{theorem}[Finite-action quantum linear bandits]\label{thm:finite-dimension}
  For a finite action set $\cA\subseteq\R^d$ with $n=|\cA|$,
  Algorithm~\ref{alg:finite-qlb} with $\delta=T^{-2}$ satisfies, under the
  raw-moment assumption,
  \begin{equation}\label{eq:finite-dimension-regret-raw}
    \Reg_T=\widetilde O_\alpha\!\left(
    u^{\frac1{1+\alpha}}
    d^{\frac{1+3\alpha}{2(1+\alpha)}}
      (\log(nT))^{\frac{2\alpha}{1+\alpha}}
    T^{\frac{1-\alpha}{1+\alpha}}
    +d\log T\log(nT)\right).
  \end{equation}
  The tilde hides scalar-estimator and phase logarithms, but not the displayed
  dependence on $n$.
\end{theorem}

\begin{proof}
  Condition on \eqref{eq:finite-simultaneous}.  The induction in the proof of
  \Cref{thm:mab-upper} shows that $a^\star$ is never eliminated and that every
  $a\in\cV_\ell$ has gap at most $8\eps_\ell$.  In particular, all queried
  support actions have this gap.  From
  \eqref{eq:finite-replicate-raw} and $H_\ell=O(\log(nT))$, the accuracy-dependent
  part of the raw phase cap {$C_\ell=6H_\ell U_\ell^{\rm raw}$} is
  \[
    {\Lambda\cdot{}}O_\alpha\!\left(
    u^{\frac1{2\alpha}}
    d^{\frac{1+3\alpha}{4\alpha}}
    \eps_\ell^{-\frac{1+\alpha}{2\alpha}}\log(nT)\right).
  \]
  If $L$ is the last completed phase, the budget test and geometric growth give
  \[
    \eps_L=\widetilde O_\alpha\!\left(
    u^{\frac1{1+\alpha}}
    d^{\frac{1+3\alpha}{2(1+\alpha)}}
      (\log(nT))^{\frac{2\alpha}{1+\alpha}}
    T^{-\frac{2\alpha}{1+\alpha}}\right){;}
  \]
  {inverting the budget relation $T\asymp C_L$ produces the factor
  $(H_L\Lambda)^{2\alpha/(1+\alpha)}$, which is the displayed
  $(\log(nT))^{2\alpha/(1+\alpha)}$ times a polylogarithmic factor absorbed
  in $\widetilde O_\alpha$.  The overhead $\Lambda$ therefore enters the
  regret bound only through this polylogarithmic factor.}
  Both terminal exploitation and the geometric sum of exploration regret are at
  most the first term of \eqref{eq:finite-dimension-regret-raw}.  The ceilings in
  the $O(d)$ support allocations, repeated $O(\log(nT))$ times over
  $O(\log T)$ phases, give the additive term.  The failure event contributes
  $2T\delta$.
\end{proof}

\subsection{General action sets}\label{app:general-qlb}

Let $\cA\subseteq\{a\in\R^d:\|a\|_2\le1\}$ be compact.  For an active set
$\cV_\ell$ of rank $d_\ell$, compute the design in \Cref{lem:g-design} and
estimate every support mean to accuracy
\begin{equation}\label{eq:general-support-accuracy}
  \rho_\ell=\frac{\eps_\ell}{\sqrt{c_1d_\ell}}
\end{equation}
with failure probability $\delta/[2|S_\ell|(\ell+1)^2]$.  Use QTME on every
support action.  On the resulting event,
Cauchy--Schwarz gives, simultaneously for all $a\in\cV_\ell$,
\begin{align}
  |\widetilde\mu_\ell(a)-\mu(a)|
   & \le
  \left(\sum_{a_i\in S_\ell}\pi_\ell(a_i)
  |a_i^\top M_\ell^+a|^2\right)^{1/2}
  \left(\sum_{a_i\in S_\ell}\pi_\ell(a_i)|e_i|^2\right)^{1/2}\notag \\
   & \le \sqrt{c_1d_\ell}\,\rho_\ell=\eps_\ell.
  \label{eq:general-uniform-dimension}
\end{align}
Thus the probability union bound is only over $O(d_\ell)$ support actions,
never over the possibly uncountable active set.

Up to the displayed scalar confidence logarithms in \eqref{eq:qtme-cost}
{(with $\delta=T^{-2}$, a factor $(\log T)^{5/2}$ per support action that
enters the regret only through $\widetilde O_\alpha$)}, the
phase-query cost is
\begin{equation}
  Q_\ell^{\rm raw}
  =\widetilde O_\alpha\!\left(
  u^{\frac1{2\alpha}}
  d_\ell^{1+\frac{1+\alpha}{4\alpha}}
  \eps_\ell^{-\frac{1+\alpha}{2\alpha}}+d_\ell\right),
  \label{eq:general-phase-raw}
\end{equation}

\begin{theorem}[General-action quantum linear bandits]\label{thm:general-dimension}
  Assume access to a small-support approximate $G$-design and a
  linear-optimization oracle on every active set.  For every compact action set,
  under the raw-moment assumption Algorithm~\ref{alg:general-qlb} with
  $\delta=T^{-2}$ satisfies
  \begin{equation}\label{eq:general-dimension-regret-raw}
    \Reg_T=\widetilde O_\alpha\!\left(
    u^{\frac1{1+\alpha}}
    d^{\frac{1+5\alpha}{2(1+\alpha)}}
    T^{\frac{1-\alpha}{1+\alpha}}+d\log T
    \right).
  \end{equation}
  The bound is independent of $|\cA|$ and of every covering number.
\end{theorem}

\begin{proof}
  The support-level failure probabilities are summable over actions and phases,
  so \eqref{eq:general-uniform-dimension} holds in every completed phase with
  probability at least $1-\delta$.  On this event, the same elimination induction
  as in \Cref{thm:mab-upper} preserves $a^\star$ and bounds every active gap in
  phase $\ell$ by $8\eps_\ell$.  For the raw model, the last-phase budget
  relation from \eqref{eq:general-phase-raw} is
  \[
    T\asymp
    u^{\frac1{2\alpha}}
    d^{1+\frac{1+\alpha}{4\alpha}}
    \eps_L^{-\frac{1+\alpha}{2\alpha}},
  \]
  up to polylogarithmic factors.  Therefore
  \[
    T\eps_L=\widetilde O_\alpha\!\left(
    u^{\frac1{1+\alpha}}
    d^{\frac{1+5\alpha}{2(1+\alpha)}}
    T^{\frac{1-\alpha}{1+\alpha}}\right).
  \]
  This bounds terminal exploitation; multiplying every phase cap by its
  $O(\eps_\ell)$ active gap and summing the geometric series gives the same
  order for exploration.  Support rounding over $O(\log T)$ phases gives
  $d\log T$ up to confidence logarithms, and the failure event contributes
  $2T\delta$.
\end{proof}

\subsection{A hypercube instance under the hybrid argument}\label{app:hypercube}

Classically, general-action linear bandits are separated from $d$-armed bandits by the instance of \citet[Theorem~1]{tajdini2025}: independent signs on the coordinates of $\theta^\star$, rare-event Bernoulli rewards, and an action set in which every action is informative about all coordinates.  We show that, under the stopped-query hybrid argument
of \Cref{lem:stopped-hybrid}, such an instance yields exactly the rate of
\Cref{thm:qlb-lower}, and we identify the step at which the classical and
quantum computations part ways.

\paragraph{Instance.}
Fix $g,m_0,B>0$ to be chosen.  Let
$\cA_{\rm cube}=\{a_s:s\in\{\pm1\}^d\}\subset\R^{d+1}$ with
\[
  a_s=\tfrac{1}{\sqrt2}\bigl(1,\,s_1/\sqrt d,\ldots,s_d/\sqrt d\bigr),
  \qquad\|a_s\|_2=1,
\]
and for $\sigma\in\{\pm1\}^d$ let
$\theta_\sigma=\sqrt2\,(m_0,\,g\sigma_1,\ldots,g\sigma_d)$, so that
\[
  \mu_\sigma(a_s)=a_s^\top\theta_\sigma
  =m_0+\frac{g}{\sqrt d}\sum_{i=1}^d s_i\sigma_i
  \in\bigl[m_0-\sqrt d\,g,\;m_0+\sqrt d\,g\bigr].
\]
The reward of $a_s$ equals $B$ with probability $p_\sigma(a_s)=\mu_\sigma(a_s)/B$
and $0$ otherwise, with the canonical planar oracle of
\Cref{thm:mean-lower}.  We impose $\sqrt d\,g\le m_0/2$, so that with
$p_0:=m_0/B$ every $p_\sigma(a_s)$ lies in $[p_0/2,3p_0/2]$, and we set
$B=(2u/(3p_0))^{1/(1+\alpha)}$, so that every reward distribution satisfies
$\E|Y|^{1+\alpha}\le\tfrac32p_0B^{1+\alpha}=u$.  For $m_0\le1/2$ all
parameters have norm at most one.  The optimal action under $\sigma$ is
$a_\sigma$, and the gap of $a_s$ is
\[
  \Delta_\sigma(a_s)=\frac{2g}{\sqrt d}\,\bigl|\{i\le d:s_i\ne\sigma_i\}\bigr|.
\]

\begin{proposition}[Hypercube instance under the hybrid argument]\label{prop:hypercube}
  There are universal constants $c,C>0$ such that, for every $d\ge1$ and
  $T\ge Cd$, every quantum linear-bandit policy on $\cA_{\rm cube}$ satisfies
  \[
    \max_{\sigma\in\{\pm1\}^d}\Reg_T(\theta_\sigma)
    \ge c\,T\min\Bigl\{1,\;
      u^{\frac1{1+\alpha}}\Bigl(\frac dT\Bigr)^{\frac{2\alpha}{1+\alpha}}\Bigr\},
  \]
  which is the polynomial term of \Cref{thm:qlb-lower} (the instance has
  dimension $d+1$, which changes the rate only by a constant factor).  Within this family
  of instances, the hybrid argument gives no larger rate for any choice of
  $g$, $m_0$ and $B$.
\end{proposition}

\begin{proof}
  Fix a coordinate $i$ and $\sigma\in\{\pm1\}^d$, and let $\sigma^{\oplus i}$
  be $\sigma$ with its $i$th sign flipped.  For every action $a_s$ the two
  rare-event probabilities differ by
  $|p_\sigma(a_s)-p_{\sigma^{\oplus i}}(a_s)|=2g/(\sqrt d\,B)$, and both lie
  in $[p_0/2,3p_0/2]$.  Since the canonical oracle $\mathcal O_r$ is the
  planar rotation by $\arcsin\sqrt r$ and
  $\frac{d}{dr}\arcsin\sqrt r=\frac1{2\sqrt{r(1-r)}}\le\sqrt{2/p_0}$ on
  this interval (for $p_0\le1/2$), the two oracles of $a_s$ differ in
  operator norm by at most
  \[
    D:=\sup_{s}\bigl\|\mathcal O_{p_\sigma(a_s)}
      -\mathcal O_{p_{\sigma^{\oplus i}}(a_s)}\bigr\|_{\rm op}
    \le\sqrt{\frac2{p_0}}\,|p_\sigma(a_s)-p_{\sigma^{\oplus i}}(a_s)|
    =\frac{2\sqrt2\,g}{\sqrt d\,B\sqrt{p_0}}.
  \]
  Purify the policy as in the proof of \Cref{lem:stopped-hybrid}.  Each
  query step is a direct sum over actions of the corresponding oracles or
  their inverses, so the purified runs under $\sigma$ and $\sigma^{\oplus i}$
  differ in each query step by at most $D$ in operator norm, and after $T$
  rounds their final states are at Euclidean distance at most $TD$.  Hence
  the laws of the action transcript $(a_{s_1},\ldots,a_{s_T})$ under the two
  instances have total-variation distance at most $TD$.

  Let $W_i:=|\{t\le T:(s_t)_i\ne\sigma_i\}|$ count the rounds in which the
  $i$th sign is wrong under $\sigma$; under $\sigma^{\oplus i}$ the same
  transcript has $T-W_i$ wrong rounds for coordinate $i$.  Since
  $W_i\in[0,T]$ is a function of the transcript,
  \[
    \E_{\sigma}W_i+\E_{\sigma^{\oplus i}}(T-W_i)\ge T(1-TD).
  \]
  Choose $g$ so that the right-hand side equals $1/2$ with $TD\le1/2$, that is
  $g=\sqrt d\,B\sqrt{p_0}/(4\sqrt2\,T)$.  Summing over $i$ and averaging over
  $\sigma\in\{\pm1\}^d$ (the map $\sigma\mapsto\sigma^{\oplus i}$ is a
  bijection) gives $2^{-d}\sum_\sigma\sum_{i}\E_\sigma W_i\ge dT/4$, hence
  \[
    \max_\sigma\Reg_T(\theta_\sigma)
    \ge2^{-d}\sum_\sigma\frac{2g}{\sqrt d}\sum_{i=1}^d\E_\sigma W_i
    \ge\frac{\sqrt d\,gT}{2}
    =\frac{d\,B\sqrt{p_0}}{8\sqrt2}.
  \]
  It remains to choose $p_0$.  The validity constraint
  $\sqrt d\,g\le m_0/2=p_0B/2$ reads $\sqrt{p_0}\ge d/(2\sqrt2\,T)$, which
  is where the horizon enters.  Since
  $B\sqrt{p_0}=(2u/3)^{1/(1+\alpha)}p_0^{\frac12-\frac1{1+\alpha}}$ is
  non-increasing in $p_0$ for $\alpha\le1$, the bound is largest at the
  smallest admissible value $p_0\asymp(d/T)^2$, where
  \[
    d\,B\sqrt{p_0}
    \asymp d\,u^{\frac1{1+\alpha}}\Bigl(\frac dT\Bigr)^{\frac{\alpha-1}{1+\alpha}}
    =u^{\frac1{1+\alpha}}d^{\frac{2\alpha}{1+\alpha}}T^{\frac{1-\alpha}{1+\alpha}}.
  \]
  When this choice would violate $m_0\le1/2$, that is in the saturated
  regime $u^{1/(1+\alpha)}(d/T)^{2\alpha/(1+\alpha)}\gtrsim1$, fixing $p_0$
  at a small constant gives $\Omega(T)$; this proves the displayed bound.
  For the last claim, the argument only uses $D\lesssim g/(\sqrt d\,B\sqrt{p_0})$
  and a per-round regret of order $\sqrt d\,g$, whose ratio
  $1/(dB\sqrt{p_0})$ does not depend on $g$; the remaining freedom is
  $p_0$, whose admissible range and optimum are the ones above.
\end{proof}

\paragraph{Why the geometry does not help the hybrid argument.}
The two dilutions cancel.  Each wrong sign costs regret $2g/\sqrt d$ per
round, and each query moves the two purified states by at most
$D\propto g/\sqrt d$: both are linear in the per-coordinate perturbation
$g/\sqrt d$, so a policy that learns the $d$ coordinates in parallel pays,
per unit of distinguishability, exactly what the $d$-armed policy pays.  The
classical argument differs in one place.  The Kullback--Leibler divergence
per sample about one coordinate is of order $(\Delta p)^2/p_0\propto g^2/d$,
quadratic in the perturbation, so information is diluted by $1/d$ while
regret is diluted only by $1/\sqrt d$.  Repeating the computation above with
$g^2/(dB^2p_0)$ in place of $D$ gives $p_0\asymp d^2/T$ and the classical
rate $u^{1/(1+\alpha)}d^{2\alpha/(1+\alpha)}T^{1/(1+\alpha)}$ of
\citet{tajdini2025}, which exceeds the classical $d$-armed rate
$u^{1/(1+\alpha)}d^{\alpha/(1+\alpha)}T^{1/(1+\alpha)}$ by
$d^{\alpha/(1+\alpha)}$.  
Hybrid arguments applied to instances of this type therefore inherit the
cancellation, and a separation requires a different construction or
technique.  Concurrent work obtains one at $\alpha=1$: \citet{liu2026regret}
prove $\Omega(d^{3/2}\log(1+T/d^{3/2}))$ for bounded rewards on a spherical
cap, on which gaps are quadratic in the distance to the optimal action,
through a posterior Fisher-information bound for adaptive queries with quantum
memory and a matrix Cram\'er--Rao argument.  Their information bound depends
on the oracle family only through the norm $L$ of the derivative of the
oracle with respect to the reward mean, which is of order $1/(B\sqrt{p_0})$
for the rare-event oracles above.  We expect that combining it with these
oracles yields a compact-action lower bound of order
$u^{1/(1+\alpha)}d^{3\alpha/(1+\alpha)}T^{(1-\alpha)/(1+\alpha)}$, which
would reduce the compact-action gap to $d^{(1-\alpha)/(2(1+\alpha))}$, the
exponent of the classical gap \citep{tajdini2025}; we leave its verification
to future work.

\section{Extension to Bounded Central Moments}\label{app:central}

This appendix collects the complete extension to the translation-invariant
central-moment model.  It is deliberately separated from the main paper so
that the main notation and algorithms use only the raw-moment scale $u$.

\subsection{Central-moment model}

For every action $a$, assume
\begin{equation}\label{eq:central-moment}
  \E|Y_a-\mu(a)|^{1+\alpha}\le v,
  \qquad \mu(a)=\E Y_a,
\end{equation}
where $v>0$ is known but $\mu(a)$ is not.  Define
\begin{equation}\label{eq:central-class}
  \cH_\alpha^{\rm cen}(v)
  :=\left\{\nu:\ |\E_\nu Y|\le1,\
  \E_\nu|Y-\E_\nu Y|^{1+\alpha}\le v\right\}.
\end{equation}
Unlike the raw condition, \eqref{eq:central-moment} is invariant under
translations.  It controls deviations about an unknown center and therefore
does not justify truncating $Y_a$ about zero.  A central-moment estimator must
first locate $\mu(a)$ coarsely and then estimate a truncated residual.

For reference, Jensen's inequality and
$|x-y|^{1+\alpha}\le2^\alpha(|x|^{1+\alpha}+|y|^{1+\alpha})$ give
\begin{equation}\label{eq:moment-relations}
  \E|Y_a|^{1+\alpha}\le u
  \quad\Longrightarrow\quad
  \E|Y_a-\mu(a)|^{1+\alpha}\le2^{1+\alpha}u.
\end{equation}
Conversely, when $|\mu(a)|\le1$,
\begin{equation}\label{eq:central-to-raw}
  \E|Y_a-\mu(a)|^{1+\alpha}\le v
  \quad\Longrightarrow\quad
  \E|Y_a|^{1+\alpha}\le2^\alpha(v+1).
\end{equation}
These implications compare the model classes; throughout this appendix the
direct central results use $v$ rather than silently replacing it by $u$.

\subsection{Central-moment quantum mean estimation}

The high-probability estimator of \citet{luo2026quantum} uses a
center--truncate--estimate procedure.  The initial center is essential because
$\mu(a)$ is unknown.

\begin{algorithm}[H]
  \caption{Scalar central-moment QHTME (specialization of \cite{luo2026quantum})}
  \label{alg:central-qhtme}
  \small
  \textbf{Input:} oracle $\mathcal O_a$, $v$, $\alpha$, accuracy $\rho$, and
  failure probability $\delta$.
  \begin{enumerate}
    \item Set $\bar\rho\leftarrow\min\{\rho,v^{1/(1+\alpha)}\}$ and use
          $N_{\rm c}=C_\alpha\lceil\log(3/\delta)\rceil$ measured oracle samples in
          CHTME to obtain a rough center $\zeta$ satisfying
          $|\zeta-\mu(a)|\le C_\alpha v^{1/(1+\alpha)}$ with probability at least
          $1-\delta/3$.
    \item Define $Z=(Y_a-\zeta)\mathbf1\{|Y_a-\zeta|\le B\}$ with
          \[
            B=\left(\frac{3\cdot2^{1+\alpha}v}{\bar\rho}\right)^{1/\alpha},
            \qquad L=2^{1+\alpha}vB^{1-\alpha}.
          \]
    \item Apply the bounded-variance quantum mean estimator to $Z$ with budget
          \[
            N_{\rm q}=\left\lceil\max\left\{
            \log\frac3\delta,
            \frac{3\sqrt{L\log(3/\delta)}}{2\bar\rho}
            \right\}\right\rceil
          \]
          and failure probability $\delta/3$, obtaining $\widehat\mu_Z$.
    \item Output $\widehat\mu(a)=\zeta+\widehat\mu_Z$.
  \end{enumerate}
\end{algorithm}

\begin{lemma}[Central-moment QHTME \cite{luo2026quantum}]\label{lem:qhtme}
  Under \eqref{eq:central-moment}, for every $\rho>0$,
  Algorithm~\ref{alg:central-qhtme} satisfies
  \[
    \Pr(|\widehat\mu(a)-\mu(a)|>\rho)\le\delta
  \]
  and has deterministic query bound
  \begin{equation}\label{eq:qhtme-cost}
    Q_{\rm cen}(\rho,\delta;v)
    =\widetilde O_\alpha\!\left(
    v^{\frac1{2\alpha}}\rho^{-\frac{1+\alpha}{2\alpha}}
    \sqrt{\log\frac1\delta}+\log\frac1\delta\right).
  \end{equation}
  For $\rho>v^{1/(1+\alpha)}$, running the estimator at fallback accuracy
  $v^{1/(1+\alpha)}\le\rho$ gives the same displayed form.  The tilde hides
  logarithms in the accuracy ratio but not the principal confidence factors.
\end{lemma}

\begin{remark}[CHTME is only the pilot]
  CHTME is a classical robust mean estimator applied to measured oracle samples.
  It locates the unknown center within the noise scale.  The
  accuracy-dependent quantum speedup comes from estimating the truncated
  residual in Steps~2--3.  The pilot can be cached after the required confidence
  has been reached.
\end{remark}

For finite-action linear bandits we need an unbiased estimator rather than a
high-probability scalar estimate.

\begin{lemma}[Unbiased central-moment QUHTME \cite{luo2026quantum}]\label{lem:quht}
  Under \eqref{eq:central-moment}, for every
  $\rho\in(0,v^{1/(1+\alpha)}]$, QUHTME returns an estimate satisfying
  \begin{equation}\label{eq:quht-moment}
    \E\widehat\mu(a)=\mu(a),
    \qquad
    \E|\widehat\mu(a)-\mu(a)|^{1+\alpha}\le\rho^{1+\alpha},
  \end{equation}
  using
  \begin{equation}\label{eq:quht-cost}
    {\Lambda\cdot O_\alpha\!\left(
    v^{\frac1{2\alpha}}\rho^{-\frac{1+\alpha}{2\alpha}}
    \right)}
  \end{equation}
  queries in expectation {, with the same polylogarithmic overhead $\Lambda$
  as in \Cref{lem:raw-unbiased}}.  Equivalently, for {a nominal budget $q$,
  the procedure makes at most $\Lambda q$ queries in expectation and} its
  mean-zero error $e$ satisfies
  \begin{equation}\label{eq:quht-budget}
    \E e=0,
    \qquad
    \E|e|^{1+\alpha}\le{C_\alpha\,v\,q^{-2\alpha}}.
  \end{equation}
  The random query count is part of the MLMC construction.  The centering and
  its CHTME-type pilot are internal; the algorithm never receives $\mu(a)$.
\end{lemma}

\subsubsection{Derivation of the raw unbiased interface}
\label{app:central-raw-corollary}

Under the raw assumption, \eqref{eq:moment-relations} supplies central scale
$2^{1+\alpha}u$.  Applying \Cref{lem:quht} with that scale and absorbing the
$\alpha$-dependent constant gives
\eqref{eq:raw-unbiased-moment}--\eqref{eq:raw-unbiased-budget}.  This proves
\Cref{lem:raw-unbiased}.  The main paper therefore needs neither the unknown
center nor the symbol $v$ in its finite-action algorithm.

\subsection{Central-moment quantum multi-armed bandits}

For $P_r=(1-r)\delta_0+r\delta_B$,
\begin{equation}\label{eq:central-bernoulli}
  \E_{P_r}|Y-\E Y|^{1+\alpha}
  =B^{1+\alpha}\!\left[r(1-r)^{1+\alpha}+(1-r)r^{1+\alpha}\right].
\end{equation}
Set $B=(v/(2p))^{1/(1+\alpha)}$ and take
$r\in\{p/2,p\}$.  Since the bracket in \eqref{eq:central-bernoulli} is at
most $2r$, both rare-event distributions satisfy
\eqref{eq:central-moment}.  Their mean separation is
\[
  \Delta=\Theta\!\left(
  v^{\frac1{1+\alpha}}p^{\frac{\alpha}{1+\alpha}}
  \right),
\]
whereas their oracle separation remains $\Theta(\sqrt p)$.  Hence the stopped
hybrid proof of \Cref{thm:mean-lower} gives
\begin{equation}\label{eq:central-mean-lower}
  \E_{P_-}N
  =\Omega\!\left(
  v^{\frac1{2\alpha}}
  \Delta^{-\frac{1+\alpha}{2\alpha}}
  \right).
\end{equation}

\begin{theorem}[Central-moment QMAB bounds]\label{thm:mab-central}
  For $T\ge CK$,
  \[
    \inf_{\mathsf{Alg}}
    \sup_{\nu\in(\cH_\alpha^{\rm cen}(v))^K}
    \Reg_T(\mathsf{Alg},\nu)
    \ge cT\min\!\left\{1,
    v^{\frac1{1+\alpha}}
    \left(\frac KT\right)^{\frac{2\alpha}{1+\alpha}}
    \right\}.
  \]
  When $v=\Theta(1)$, the lower bound also contains
  $\Omega(K\log(T/K))$.  The central-moment version of
  Algorithm~\ref{alg:qmab-elimination}, obtained by setting
  \[
    q_\ell=Q_{\rm cen}(\eps_\ell,\delta_\ell;v),
  \]
  satisfies
  \[
    \Reg_T=\widetilde O_\alpha\!\left(
    v^{\frac1{1+\alpha}}K^{\frac{2\alpha}{1+\alpha}}
    T^{\frac{1-\alpha}{1+\alpha}}+K\log T
    \right).
  \]
\end{theorem}

\begin{proof}
  For the lower bound, use \eqref{eq:central-mean-lower} in the one-sided
  bandit-to-testing reduction and balance its two branches exactly as in
  \Cref{thm:mab-lower}.  The bounded-reward construction supplies the additive
  logarithmic term.  For the upper bound, \Cref{lem:qhtme} gives the same
  $\eps_\ell^{-(1+\alpha)/(2\alpha)}$ accuracy exponent as raw QTME.  Repeating
  the elimination proof with $Q_{\rm cen}$ yields the displayed rate.  The pilot
  and additive confidence term affect only logarithmic factors and the
  $K\log T$ rounding term.
\end{proof}

\subsection{Central-moment quantum linear bandits}

\subsubsection{Lower bounds}

Use the actions in \eqref{eq:actions}, the parameters in
\eqref{eq:theta-family}, and the central rare-event distributions above.

\begin{theorem}[Central-moment QLB lower bounds]\label{thm:qlb-central-lower}
  For every $d\ge2$ and $T\ge Cd$, there is a fixed action set with
  $|\cA|=d$ such that every QLB policy suffers
  \[
    \Reg_T=\Omega\!\left(
    T\min\!\left\{1,
    v^{\frac1{1+\alpha}}
    \left(\frac dT\right)^{\frac{2\alpha}{1+\alpha}}
    \right\}\right).
  \]
  The same statement holds on the compact infinite set $\cA_{\rm ray}$ in
  \eqref{eq:ray-actions}.  When $v=\Theta(1)$, both settings also admit the
  additive lower bound $\Omega(d\log(T/d))$.
\end{theorem}

\begin{proof}
  The finite embedding reproduces the central-moment QMAB hard family with
  $K=d$.  On the ray extension, assign reward $B$ with probability $tr_i$ at
  $ta_i$.  Equation~\eqref{eq:central-bernoulli} bounds the central moment, and
  the endpoint dominates the oracle separation for every $t\in[0,1]$.  The
  proof of \Cref{thm:ray-lower} then applies with $v$ in place of $u$.
\end{proof}

\subsubsection{Finite action sets}

For the design in \Cref{lem:g-design}, allocate
\begin{equation}\label{eq:finite-allocation-central}
  q_{\ell,i}^{\rm cen}
  =\left\lceil c_\alpha
  v^{\frac1{2\alpha}}
  d_\ell^{\frac{1+\alpha}{4\alpha}}
  \eps_\ell^{-\frac{1+\alpha}{2\alpha}}
  \sqrt{\pi(a_i)}\right\rceil.
\end{equation}
Independent QUHTME estimates and the von Bahr--Esseen argument give the same
fixed-action prediction guarantee as \eqref{eq:finite-fixed-action}, with
one-replicate expected cost
\begin{equation}\label{eq:finite-replicate-central}
  U_\ell^{\rm cen}
  {{}=\Lambda\sum_i q_{\ell,i}^{\rm cen}{}}
  =\widetilde O_\alpha\!\left(
  v^{\frac1{2\alpha}}
  d_\ell^{\frac{1+3\alpha}{4\alpha}}
  \eps_\ell^{-\frac{1+\alpha}{2\alpha}}+d_\ell\right).
\end{equation}
Indeed, \eqref{eq:quht-budget} yields
\[
  \E\left|\sum_i\gamma_i(a)e_i\right|^{1+\alpha}
  \le C_\alpha v\sum_i|\gamma_i(a)|^{1+\alpha}
  (q_{\ell,i}^{\rm cen})^{-2\alpha},
\]
and substituting \eqref{eq:finite-allocation-central} reduces the right-hand
side to $C_\alpha c_\alpha^{-2\alpha}\eps_\ell^{1+\alpha}$.  Timeout at
$6U_\ell^{\rm cen}$, followed by the same action-wise median amplification as
Algorithm~\ref{alg:finite-qlb}, gives simultaneous phase accuracy.

\begin{theorem}[Central-moment finite-action QLB upper bound]
  \label{thm:finite-central}
  For $n=|\cA|$, the preceding central-moment variant of
  Algorithm~\ref{alg:finite-qlb} satisfies
  \begin{equation}\label{eq:finite-dimension-regret-central}
    \Reg_T=\widetilde O_\alpha\!\left(
    v^{\frac1{1+\alpha}}
    d^{\frac{1+3\alpha}{2(1+\alpha)}}
      (\log(nT))^{\frac{2\alpha}{1+\alpha}}
    T^{\frac{1-\alpha}{1+\alpha}}
    +d\log T\log(nT)\right).
  \end{equation}
\end{theorem}

\begin{proof}
  Use \eqref{eq:finite-replicate-central} in place of
  \eqref{eq:finite-replicate-raw} in the proof of
  \Cref{thm:finite-dimension}.  Inverting the last-phase budget produces the
  displayed power of $v$, while all dimension, cardinality, and horizon
  exponents are unchanged.
\end{proof}

\subsubsection{General compact action sets}

Use QHTME at every design support point with accuracy
$\rho_\ell=\eps_\ell/\sqrt{c_1d_\ell}$.  The support union bound and the
deterministic reconstruction argument in
\eqref{eq:general-uniform-dimension} remain unchanged.  The phase-query cost is
\begin{equation}\label{eq:general-phase-central}
  Q_\ell^{\rm cen}
  =\widetilde O_\alpha\!\left(
  v^{\frac1{2\alpha}}
  d_\ell^{1+\frac{1+\alpha}{4\alpha}}
  \eps_\ell^{-\frac{1+\alpha}{2\alpha}}+d_\ell\right).
\end{equation}

\begin{theorem}[Central-moment general-action QLB upper bound]
  \label{thm:general-central}
  Under the design and linear-optimization oracle assumptions of
  \Cref{thm:general-dimension}, the central-moment variant of
  Algorithm~\ref{alg:general-qlb} satisfies
  \begin{equation}\label{eq:general-dimension-regret-central}
    \Reg_T=\widetilde O_\alpha\!\left(
    v^{\frac1{1+\alpha}}
    d^{\frac{1+5\alpha}{2(1+\alpha)}}
    T^{\frac{1-\alpha}{1+\alpha}}+d\log T
    \right).
  \end{equation}
  The guarantee is independent of $|\cA|$ and every covering number.
\end{theorem}

\begin{proof}
  Use \eqref{eq:general-phase-central} in the last-phase calculation of
  \Cref{thm:general-dimension}.  Solving the budget relation for $\eps_L$ gives
  the displayed power of $v$ and the same exponents of $d$ and $T$.
\end{proof}

\section{Additional Experimental Details and Results}\label{app:exp}
\begin{figure}
  \centering
  \caption{Linear Bandits with Finite Action under Pareto Distribution}
  \includegraphics[width=\textwidth]{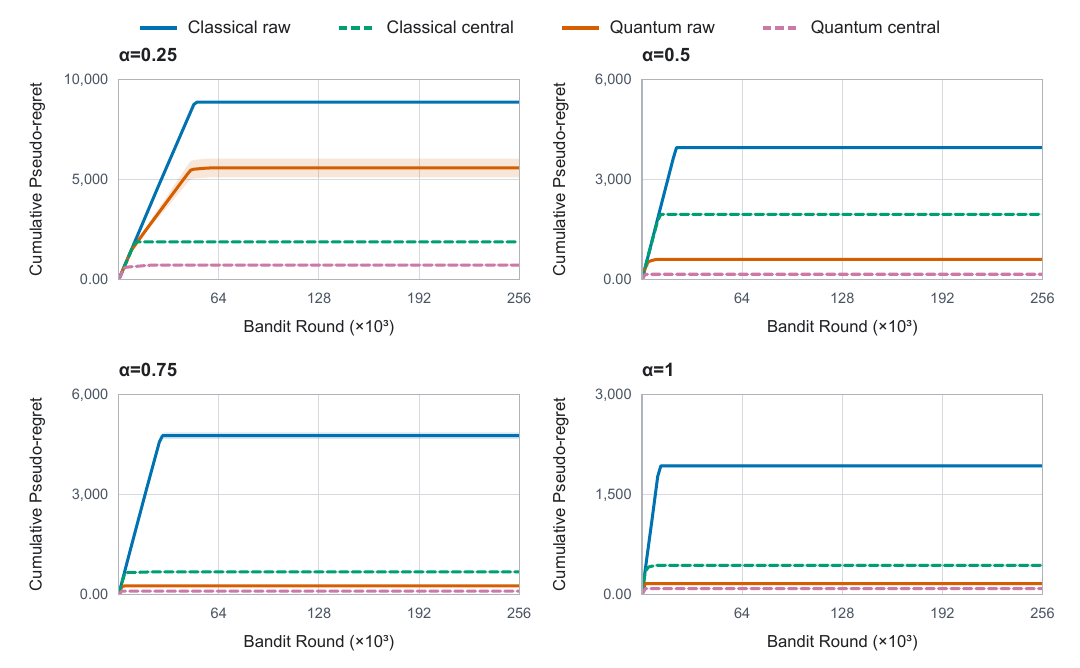}
  \label{fig:FinitePareto}
\end{figure}

\textbf{Experimental setting.}
\begin{itemize}
  \item(MAB) We consider stochastic \(K\)-armed bandits with \(K\in\{5,10\}\). The optimal mean is \(0.6\), while the suboptimality gaps are linearly spaced between \(0.08\) and \(0.24\); arm labels are randomly permuted for each \((\alpha,K)\). Rewards follow a location-shifted symmetric Pareto distribution. For \(p=1+\alpha\), where \(\alpha\in\{0.25,0.5,0.75,1\}\), the Pareto shape is \(p+0.5\), and the scale is chosen such that \(\mathbb{E}|X_a-\mu_a|^p=0.25\). We compare successive-elimination algorithms using a truncated empirical mean (classical raw), median-of-means (classical central), and idealized quantum raw and central estimators. Each quantum estimate is sampled uniformly from \([\mu_a-\epsilon_\ell,\mu_a+\epsilon_\ell]\), with its theoretical query cost charged to the horizon. The horizon is \(10^5\) for \(\alpha=0.25\) and \(10^4\) otherwise. Each curve reports the mean cumulative pseudo-regret over 500 runs with pointwise $95\%$ confidence intervals, where \(R_t=\sum_a N_a(t)(\mu^\star-\mu_a)\).


  \item(Finite Linear Bandits.) We consider two finite-action linear
bandit instances, each with $n=128$ unit-norm actions, horizon $T=256{,}000$,
and the one-sparse parameter $\theta^\star=0.6e_1$, so that the expected reward
of action $a$ is $a^\top\theta^\star=0.6a_1$. Both action sets follow a
deterministic clustered geometry that contains the optimal action $e_1$ and a
unique runner-up with gap $0.08$.
In the $d=2$ instance, reported for $\alpha\in\{0.25,0.5,0.75,1\}$ in
Figure~\ref{fig:FinitePareto}, the remaining gaps lie in $[0.12,0.24]$.
In the $d=8$ instance, reported for $\alpha=0.75$ in
Figure~\ref{fig:expMain}(c), the action set additionally contains six anchor
actions with gap $0.24$ that ensure full rank, and $120$ further actions with
gaps in $[0.12,0.24]$ whose orthogonal components are concentrated near $e_2$.
In both instances, rewards are $Y_t=a_t^\top\theta^\star+\xi_t$, where $\xi_t$
is symmetric Pareto noise with shape $1.5+\alpha$, scaled such that
$\E|\xi_t|^{1+\alpha}=0.25$. Exploration allocations are computed from a
$G$-optimal design. We compare classical raw-moment, classical central-moment,
idealized quantum raw-moment, and idealized quantum central-moment estimators
within the same phased-elimination framework. The quantum estimator is an
unbiased bounded-uniform emulator whose $(1+\alpha)$-absolute error moment
follows the principal $q^{-2\alpha}$ rate. We use $\delta=0.05$, set the
nominal budget and median-amplification constants to one, and run $200$ paired
seeds per configuration. The curves report mean cumulative pseudo-regret, and
the shaded regions are pointwise normal $95\%$ confidence intervals given by
the mean plus or minus $1.96$ standard errors.

  \item(General Linear Bandits.) We evaluate general-action linear bandits on the continuous action set \(\mathcal A=[-1/\sqrt d,1/\sqrt d]^d\) with \(d=4\), horizon \(T=256{,}000\), and the hard parameter \(\theta=0.75(1,1,1,0.05)/\|(1,1,1,0.05)\|_2\), whose small fourth coordinate makes the optimal direction difficult to identify. Rewards follow \(Y_t(a)=a^\top\theta+\xi_t\), where \(\xi_t\) is symmetric Pareto noise with shape \(1+\alpha+0.5\), scaled so that \(\mathbb E|\xi_t|^{1+\alpha}=0.25\). We consider \(\alpha\in\{0.25,0.5,0.75,1\}\) and compare classical raw-moment, classical central-moment, quantum raw-moment, and quantum central-moment estimators within the same phased elimination algorithm. Each phase uses an approximate continuous \(G\)-optimal design with tolerance \(0.1\), satisfying the numerical certificate \(G/d\leq1.1\). Classical support means are estimated by median-of-means, whereas the quantum methods use an idealized confidence-range emulator with every query charged as one bandit round. Quantum raw employs the rate-normalized median-amplified construction with \(C_{\mathrm{amp}}=1\): independent constant-confidence estimates are perturbed within their certified ranges and aggregated by an odd median. Thus, these experiments compare normalized query-complexity rates rather than simulate a gate-level, finite-constant QTME implementation. Results are averaged over 200 independent seeds, and the shaded regions denote pointwise $95\%$ Monte Carlo confidence intervals.
\end{itemize}

\begin{figure}
  \centering
  \caption{Multi-Armed Bandits under Pareto Distribution}
  \includegraphics[width=\textwidth]{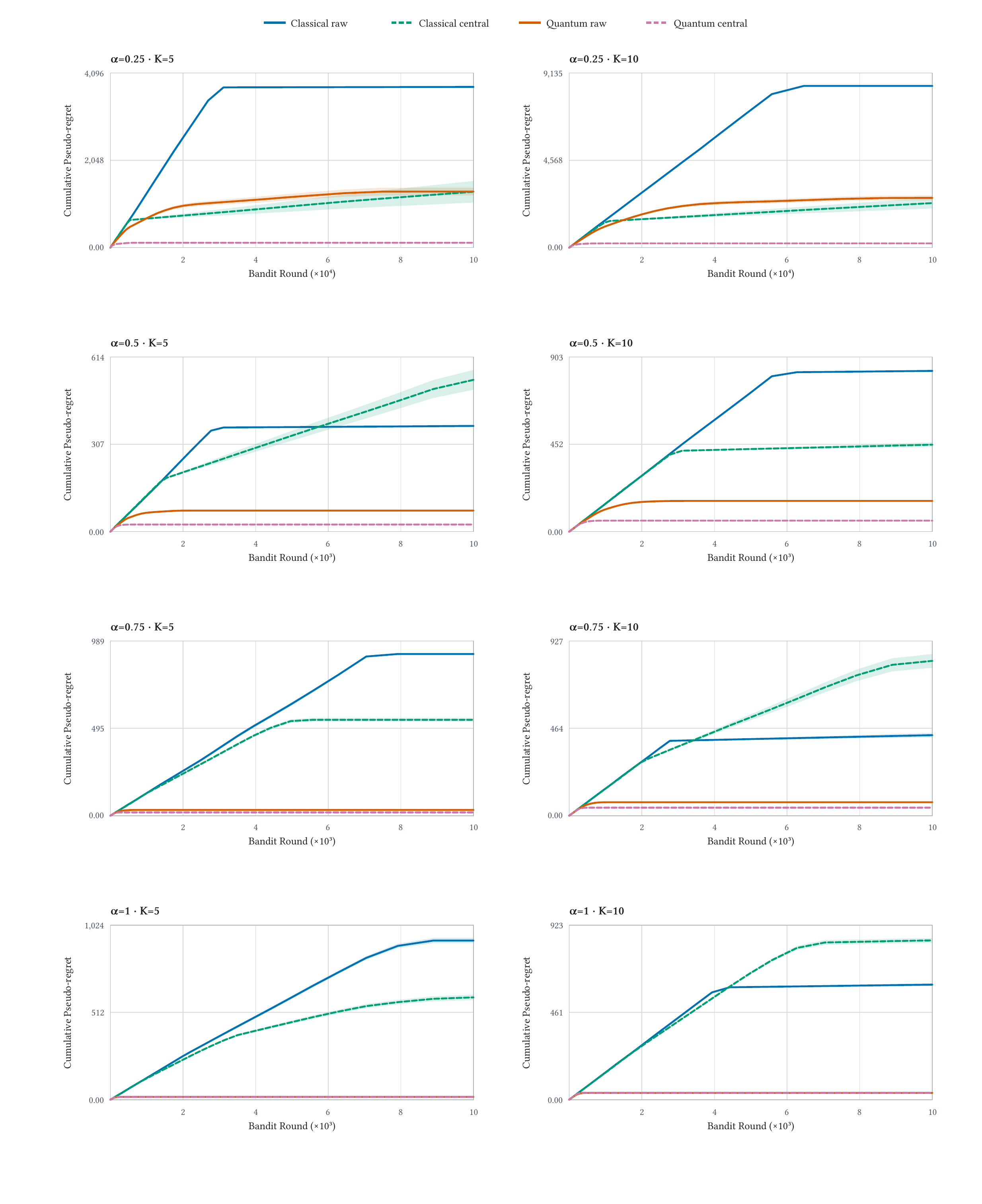}
  \label{fig:MABpareto}
\end{figure}

\begin{figure}
  \centering
  \caption{Linear Bandits with General Action under Pareto Distribution}
  \includegraphics[width=\textwidth]{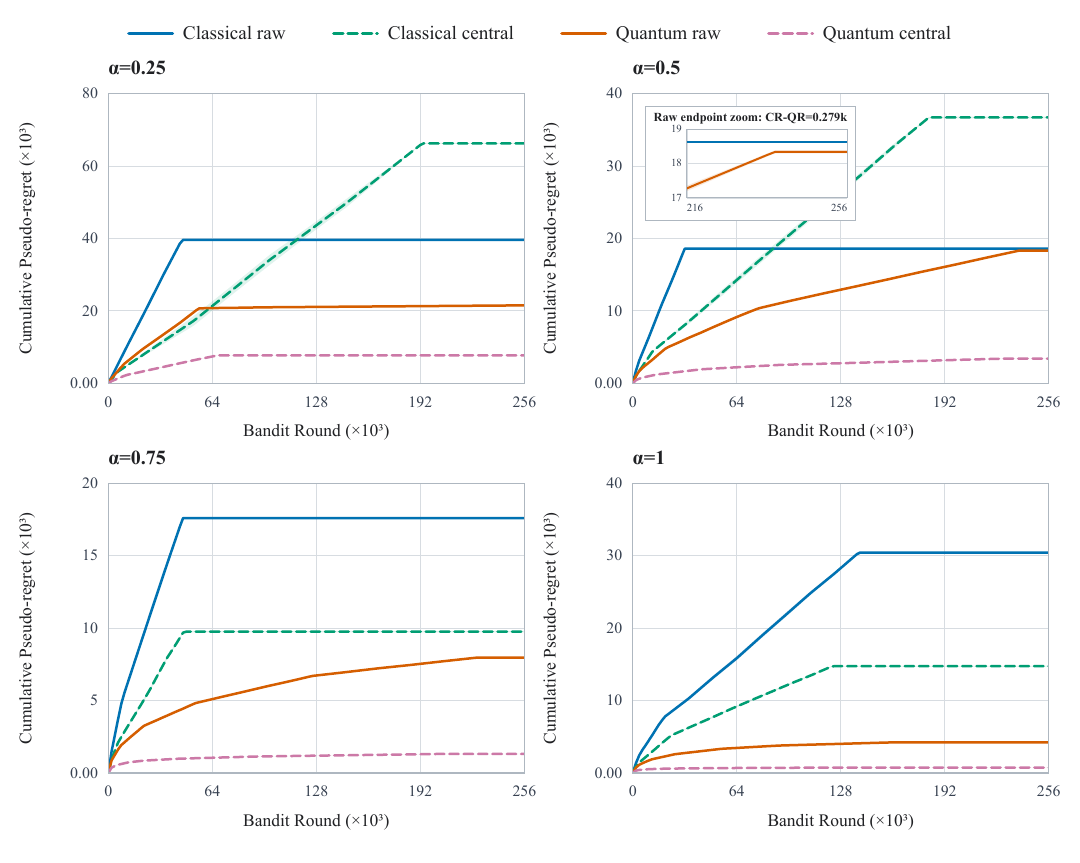}
  \label{fig:Generalpareto}
\end{figure}

\textbf{Results analysis.}
\begin{itemize}
  \item(MAB) At the displayed horizons, both idealized quantum methods achieve lower final mean cumulative pseudo-regret than their matched classical baselines in all eight settings in \Cref{fig:MABpareto}. The reduction ranges from \(65.1\%\) to \(98.2\%\) for the raw-moment methods and from \(87.3\%\) to \(97.3\%\) for the central-moment methods. For the heaviest-tailed case, \(\alpha=0.25\), quantum raw attains regrets of \(1{,}316\) and \(2{,}605\) for \(K=5\) and \(K=10\), compared with \(3{,}771\) and \(8{,}459\) for classical raw; quantum central further reduces these values to \(115\) and \(224\). For \(\alpha\geq0.5\), the final quantum regrets range from \(16\) to \(159\), substantially below the corresponding classical values. Quantum central gives the lowest regret in seven of the eight panels, while quantum raw is marginally better for \(\alpha=1,K=10\). Since the quantum estimates are sampled within the true error interval rather than generated by an explicit quantum circuit, these results should be interpreted as an estimator-rate comparison rather than hardware-level evidence.

  \item(Finite Linear Bandits.) In Figure \ref{fig:FinitePareto}, quantum central attains the lowest mean terminal regret in every panel. At \(\alpha=0.25\), the endpoint regrets are \(8{,}853.606\), \(1{,}882.770\), \(5{,}568.095\), and \(726.512\) for classical raw, classical central, quantum raw, and quantum central, respectively. In the primary paired comparison, quantum central improves over classical central by \(1{,}156.258\) regret units: the paired difference, quantum central minus classical central, is \(-1{,}156.258\), with a $95\%$ confidence interval of \([-1{,}221.294,-1{,}091.221]\). This corresponds to a \(61.41\%\) reduction in mean regret, with quantum central outperforming classical central on \(94\%\) of paired seeds. For \(\alpha=0.5,0.75,\) and \(1\), quantum-central regret is \(159.638\), \(103.193\), and \(89.659\), compared with \(1{,}954.643\), \(679.674\), and \(438.811\) for classical central, yielding reductions of \(91.83\%\), \(84.82\%\), and \(79.57\%\), respectively. Quantum raw also improves over classical raw for every \(\alpha\), although it remains worse than classical central at \(\alpha=0.25\), indicating that the centered-moment assumption is particularly consequential in the heaviest-tailed regime. 
  Thus, the results support the algorithmic comparison under the stated idealized emulator rather than a quantum-hardware claim.

  \item(General Linear Bandits.) In Figure \ref{fig:Generalpareto}, quantum raw achieves lower terminal cumulative pseudo-regret than both classical baselines for every value of \(\alpha\). In units of \(10^3\), its final regrets are \(21.540\), \(18.341\), \(7.958\), and \(4.233\) for \(\alpha=0.25,0.5,0.75,\) and \(1\), respectively, compared with \(39.635\), \(18.620\), \(9.758\), and \(14.746\) for the better of the two classical methods. These correspond to reductions of approximately \(45.7\%\), \(1.5\%\), \(18.4\%\), and \(71.3\%\). Quantum central performs best overall, attaining terminal regrets of \(7.749\), \(3.421\), \(1.308\), and \(0.746\). The apparently small separation between quantum raw and classical raw at \(\alpha=0.5\) is statistically significant: the paired difference is \(0.279\times10^3\), with $95\%$ confidence interval \([0.233,0.326]\times10^3\). This proximity results from the atomic phase schedule rather than convergence to the same rate. Classical raw completes only two phases and then exploits the optimal action with zero additional regret, whereas quantum raw completes six substantially longer but lower-gap exploration phases. Consequently, the non-monotone improvement across \(\alpha\) reflects finite-horizon phase-boundary effects, while the overall results consistently demonstrate the lower normalized query cost of the quantum estimators.
\end{itemize}

\end{document}